\pdfoutput=1
\documentclass[10pt,cameraready]{ieeeconf}
\input{glyphtounicode}
\usepackage{booktabs}
\usepackage{array}
\newtheorem{proposition}{Proposition}

\hypersetup{
  pdftitle={EvoPMG-Nav: Recursive Self-Improvement for Navigation over Physical Memory Graphs},
  pdfauthor={Fun Ken Zhu, Hanwen Liu, Jiaxuan Lu}
}

\newcommand{\PMG}{\mathcal{G}}
\newcommand{\Obs}{\mathcal{O}}
\newcommand{\Rules}{\mathcal{R}}
\newcommand{\ind}{\mathbb{I}}
\newcommand{\RP}{\textup{\textsc{Replan}}}
\newcommand{\SW}{\textup{\textsc{Switch}}}
\newcommand{\FB}{\textup{\textsc{Fallback}}}
\newcommand{\CT}{\textup{\textsc{Continue}}}
\newcommand{\NP}{\textup{\textsc{NoProgress}}}

\title{EvoPMG-Nav: Recursive Self-Improvement for Navigation over Physical Memory Graphs}

\addauthor{Fun Ken Zhu}{1}
\addauthor{Hanwen Liu}{2}
\addauthor{Jiaxuan Lu}{3,*}
\addaffiliation{1}{Independent Researcher}
\addaffiliation{2}{New York University}
\addaffiliation{3}{NoetixAI Research, AIX Community}
\affiliationbreak
\addaffiliation{}{\fontsize{9.4}{11.4}\selectfont\texttt{zhufunken@outlook.com},\;\; \texttt{hl6825@nyu.edu},\;\; \texttt{ljxlujiaxuan@gmail.com}\;\; {\normalfont($^*$Corresponding author)}}

\begin{document}
\bstctlcite{IEEEexample:BSTcontrol}
\maketitle
\suppressfloats[t]

\begin{abstract}
Deploying generalist robots across hospitals, offices, campuses, and warehouses from natural language demands vision-language-action (VLA) policies that operate without facility retraining. However, short visual context windows trap reactive VLA controllers in spatial amnesia once landmarks leave view and decision amnesia when obstacles block an approach angle. We present EvoPMG-Nav, a training-free spatial and decision memory architecture that equips frozen VLA policies with recursive self-improvement. Online, EvoPMG-Nav fuses RGB-D streams into a persistent 3D Physical Memory Graph, aligns corridor motion with Manhattan walls, and queries Attempt Memory for sub-millisecond stagnation recovery. Offline, a four-stage safety cascade evolves coordinate-free recovery rules while erasing room maps after each run. Closed-loop Isaac Sim evaluations across four 3D buildings show that EvoPMG-Nav lifts primary route arrival from 45.0\% to 81.4\%, more than doubles path efficiency, and generalizes to unseen routes.
\end{abstract}

\section{Introduction}
\label{sec:intro}

A central ambition of embodied artificial intelligence is to deploy generalist robots that can walk into any unfamiliar hospital, office tower, campus, or warehouse and execute free-form human instructions out of the box \cite{anderson2017vln,savva2019habitat}. End-to-end vision-language-action (VLA) foundation models have transformed visuomotor control by mapping raw camera streams and natural language directly into continuous velocity commands \cite{brohan2023rt2,kim2024openvla}. Asynchronous architectures such as TIC-VLA further decouple fast motor reflexes from delayed multimodal inference \cite{huang2026ticvla}, delivering agile local obstacle avoidance without facility-specific fine-tuning.

\begin{figure}[!t]
  \centering
  \includegraphics[width=0.94\columnwidth]{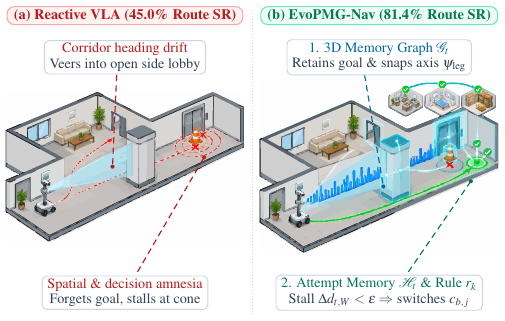}
  \caption{Conceptual overview across multi-room indoor buildings. (a) A reactive frozen VLA loses occluded landmarks, drifts into open side lobbies, and stalls repeatedly against local obstacles. (b) EvoPMG-Nav augments the frozen VLA with a persistent 3D Physical Memory Graph $\PMG_t$, Manhattan corridor alignment, symbolic Attempt Memory $\mathcal{H}_t$, and recursive offline rule evolution.}
  \label{fig:teaser}
\end{figure}

Yet scaling reactive VLA policies from short-horizon tabletops to building-scale navigation exposes two fundamental structural bottlenecks. The first bottleneck is \emph{spatial amnesia}: much as compressed sequence models lose distant context over long horizons \cite{wang2025memmamba}, a rolling visual buffer forgets target landmarks the moment they pass out of view or behind corridor corners, causing robots to drift into open side lobbies. The second bottleneck is \emph{decision amnesia}: when a crate, cart, or narrow doorway blocks one approach sector around a goal, a memoryless policy repeatedly drives toward the same obstructed viewpoint rather than systematically switching to a clear angle. Adapting multimodal backbones per building requires costly gradient updates \cite{cheng2024mmpeft}, whereas querying large language models inside the real-time control loop introduces multi-second pauses that break continuous motion.

\begin{figure*}[!t]
  \centering
  \includegraphics[width=0.94\textwidth]{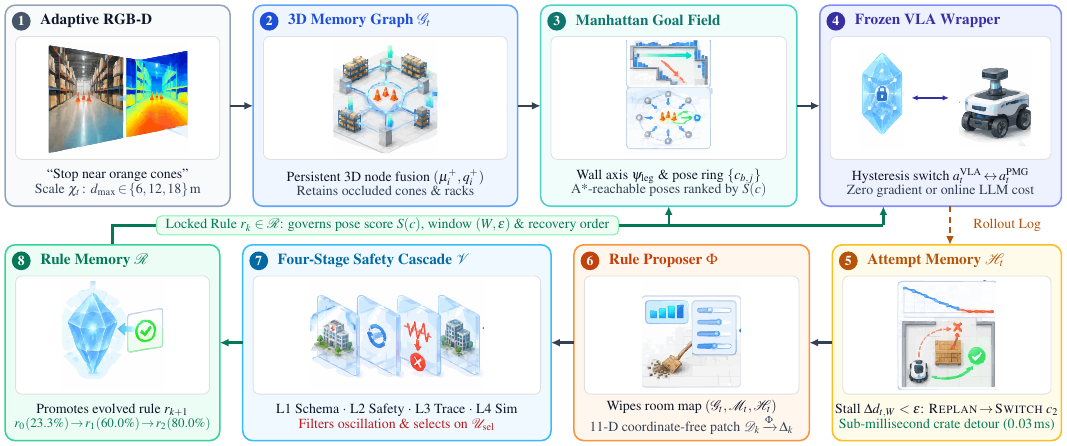}
  \caption{EvoPMG-Nav framework. Online (top), adaptive RGB-D streams populate the 3D Physical Memory Graph $\PMG_t=(V_t,E_t)$, occupancy grid $\mathcal{M}_t$, and Manhattan wall heading $\psi_{\mathrm{leg}}$, while a polar Stopping-Pose Lattice ranks A*-reachable viewpoints around target landmarks under a hysteresis control gate. Upon stagnation (bottom right), Attempt Memory $\mathcal{H}_t$ triggers sub-millisecond replanning and viewpoint switching. Offline (bottom left), room maps are wiped after every mission, exporting coordinate-free summaries $\mathcal{D}_k$ to proposer $\Phi$ and four-stage safety cascade $\mathcal{V}$ to promote evolved recovery rule $r_{k+1} \in \Rules$.}
  \label{fig:architecture}
\end{figure*}

Inspired by human multi-timescale spatial cognition, training-free policy modulation \cite{wang2026asa}, and recursive test-time self-improvement in frontier reasoning agents \cite{lu2026tte,wu2026experience}, we bridge reactive VLA reflexes with persistent spatial memory and autonomous rule evolution (Fig.~\ref{fig:teaser}). Human navigators naturally separate three memory lifetimes: a temporary mental map of the current floor, a short-term record of viewpoints already attempted around a blocked destination, and compact coordinate-free recovery habits retained long after specific room layouts are forgotten. Following this cognitive principle, EvoPMG-Nav wraps a frozen VLA with an online 3D Physical Memory Graph, a Manhattan wall-aligned goal field, an intra-mission Attempt Memory executor, and an offline recursive rule-evolution loop governed by a four-stage safety cascade.

Comprehensive closed-loop physics evaluations over frozen TIC-VLA in Isaac Sim across four large-scale 3D DynaNav buildings demonstrate transformative gains across every navigation regime, with per-route counts in Supplementary Table~S2. EvoPMG-Nav elevates primary macro route arrival from 45.0\% to 81.4\% and boosts warehouse arrival sixteen-fold from 5.0\% to 80.0\% while more than doubling path efficiency. Under physical mid-route obstructions, Attempt Memory stagnation recovery nearly triples arrival rate at sub-millisecond CPU cost, two generations of recursive rule evolution lift perturbed selection arrival from 23.3\% to 80.0\%, and the evolved wrapper transfers zero-shot to unseen routes with a gain of 24.4 percentage points in macro arrival rate. Our contributions are three-fold:
\begin{enumerate}\setlength{\itemsep}{1.5pt}\setlength{\parskip}{0pt}
  \item We introduce EvoPMG-Nav, a training-free three-tier memory architecture around a frozen VLA that decouples transient 3D Physical Memory Graphs, intra-mission Attempt Memory, and persistent coordinate-free recovery rules.
  \item We develop an online Manhattan Goal Field with multi-granularity 3D grounding and sub-millisecond stagnation recovery, paired with an offline recursive rule-evolution loop screened by a four-stage safety cascade.
  \item We demonstrate substantial state-of-the-art improvements, monotonic multi-generation self-improvement, comprehensive module ablations, and strong zero-shot generalization across closed-loop 3D buildings in Isaac Sim.
\end{enumerate}

\section{Related Work}
\label{sec:related}

\subsection{Vision-Language-Action Navigation}
Language-guided embodied navigation requires translating free-form instructions and egocentric observations into collision-free trajectories across unfamiliar interiors \cite{anderson2017vln,anderson2018evaluation,savva2019habitat}. Modular pipelines pair vision-language foundation encoders with topological waypoint search, semantic frontier maps, or video-conditioned step planners \cite{ahn2022saycan,shah2022lmnav,yokoyama2023vlfm,zhang2024navid}. End-to-end VLA models instead map multimodal tokens directly into low-level actions \cite{brohan2023rt2,kim2024openvla}, with TIC-VLA conditioning fast reactive motor heads on delayed InternVL3 representations for asynchronous control \cite{zhu2025internvl3,huang2026ticvla}. Because parameter-efficient multimodal adaptation still requires gradient training \cite{cheng2024mmpeft}, training-free activation modulation \cite{wang2026asa} motivates wrapping frozen VLA policies with external spatial and decision memory.

\subsection{Open-Vocabulary Spatial Mapping}
Open-vocabulary detectors localize arbitrary text categories in 2D images \cite{minderer2022owlvit,liu2023groundingdino,minderer2023owlv2}, complemented by multimodal spatial pointing \cite{bai2025qwen3vl} and multi-view relational hypergraphs \cite{gao2024hypergraph}. Embodied mapping lifts RGB-D detections into persistent 3D spatial maps and open-set scene graphs \cite{huang2022vlmaps,jatavallabhula2023conceptfusion,gu2023conceptgraphs,werby2024hovsg}. Motivated by mitigating long-horizon state decay in sequence models \cite{wang2025memmamba}, zero-shot navigation systems build online 3D scene graphs for object search \cite{yin2024sgnav}, universal goal navigation \cite{yin2025unigoal}, and graph-constrained language navigation \cite{yin2025gcvln}. Unlike frameworks that invoke online LLMs during control \cite{yin2025gcvln}, EvoPMG-Nav achieves zero online LLM latency by uniting Manhattan structural priors \cite{furukawa2009manhattan} with polar stopping lattices.

\begin{table*}[!t]
\centering
\caption{Closed-loop state-of-the-art comparison across four 3D building domains, unobstructed selection routes $\mathcal{U}_{\mathrm{sel}}$, overall Trial SR (\%), macro Route SR (\%), Navigation Error (NE, m), and $\mathrm{SPL}_{\mathrm{Euclid}}$ in Isaac Sim. The first four columns cover R1--R3, R2--R3, R4--R7, and R6--R7, respectively (58 trials total; see Table~S2). Gains use the displayed values.}
\label{tab:main-sota}
\footnotesize
\setlength{\tabcolsep}{4.0pt}
\begin{tabular}{@{}lccccccccc@{}}
\toprule
\textbf{Method} & \textbf{Interiors (30)} & \textbf{Office (20)} & \textbf{Camp.+Whse (28)} & \textbf{Whse.\ (20)} & \textbf{$\mathcal{U}_{\mathrm{sel}}$ SR (\%)} & \textbf{Trial (\%)} & \textbf{Route (\%)} & \textbf{NE (m) $\downarrow$} & \textbf{$\mathrm{SPL}_{\mathrm{Euclid}}$ $\uparrow$} \\
\midrule
Detector + PMG (6\,m) & 36.7 & 5.0 & 21.4 & 10.0 & 40.0 & 29.3 & 32.9 & 17.75 & 0.279 \\
TIC-VLA (Frozen SOTA) & 43.3 & 20.0 & 28.6 & 5.0 & 36.7 & 36.2 & 45.0 & 14.94 & 0.341 \\
\textbf{EvoPMG-Nav (Ours)} & \textbf{70.0} & \textbf{55.0} & \textbf{85.7} & \textbf{80.0} & \textbf{86.7} & \textbf{77.6} & \textbf{81.4} & \textbf{10.51} & \textbf{0.709} \\
\midrule
\emph{Gain over Frozen TIC-VLA} & \emph{+26.7} & \emph{+35.0} & \emph{+57.1} & \emph{+75.0} & \emph{+50.0} & \emph{+41.4} & \emph{+36.4} & \emph{$-$4.43} & \emph{+0.368} \\
\bottomrule
\end{tabular}
\end{table*}

\subsection{Self-Improving Decision Agents}
Iterative feedback loops enable autonomous agents to refine outputs \cite{madaan2023selfrefine}, accumulate verbal reflections \cite{shinn2023reflexion}, expand executable skill libraries \cite{wang2023voyager}, evolve test-time reasoning tools \cite{lu2026tte}, and distill reusable multi-agent strategies \cite{wu2026experience}. Foundation models such as DeepSeek-V3 \cite{deepseek2024v3} further power automated reward synthesis \cite{ma2023eureka}, multi-objective parameter search \cite{fu2026neuropareto}, and strict tool-contract checking \cite{lu2026fintoolbench}. Rather than mutating unconstrained code online, EvoPMG-Nav evolves a compact 11-parameter symbolic recovery rule offline through a four-stage safety cascade.

\section{Methodology}
\label{sec:method}

\subsection{Problem Formulation}
We consider an embodied agent operating under a $60\,\mathrm{Hz}$ physics clock, where synchronized RGB-D perception executes at $4\,\mathrm{Hz}$ alongside buffered odometry $T_{\mathrm{cap}}\in\mathrm{SE}(3)$ and motor-head queries $t{=}0,1,\dots$ run at $10\,\mathrm{Hz}$ to update the held velocity target slewed across interval $[f_t,f_{t+1})$. Let $\bar{\Obs}_{t:t+1}$ denote the inter-query observation bundle combining RGB-D frames under camera intrinsics $K\in\mathbb{R}^{3\times 3}$, camera-to-base mount $T_c^b\in\mathrm{SE}(3)$, and asynchronous velocity proposals $a_{\mathrm{cache}}^{\mathrm{VLA}}$ emitted by frozen VLA policy $\theta$ from natural-language instruction $x$ and stochastic runtime state $\xi_t$.

As illustrated in Fig.~\ref{fig:architecture}, online control pairs a locked coordinate-free recovery rule $r_k \in \Rules$ and corridor-guidance indicator $\sigma_{\mathrm{corr}}\in\{0,1\}$ with transient mission state $z_t = (\mathcal{S}_t^{\mathrm{map}}, \mathcal{H}_t, \mathcal{B}_t^{\mathrm{VLA}}, \mathcal{C}_t^{\mathrm{ctrl}}, \mathcal{N}_t^{\mathrm{cap}})$, which is initialized empty at the start of every mission. Here $\mathcal{S}_t^{\mathrm{map}}$ maintains the 3D Physical Memory Graph $\PMG_t{=}(V_t,E_t)$, planar occupancy grid $\mathcal{M}_t$, adaptive depth horizon $\chi_t$, sequential turn gate $g_{\mathrm{seq}}$, and obstacle-cleared stopping-pose snapshot $\mathcal{C}_{\mathrm{pose}}^{\mathrm{snap}}$. Attempt Memory $\mathcal{H}_t$ stores per-pose stall counts $n_F$, replan counts $n_{\mathrm{pose}}$, cooldown timers, and blocked sectors, while $\mathcal{B}_t^{\mathrm{VLA}}$, $\mathcal{C}_t^{\mathrm{ctrl}}$, and $\mathcal{N}_t^{\mathrm{cap}}$ hold the VLA visual buffer, active waypoint route $\pi_t$ toward latched candidate $c_{\mathrm{cur}}$, progress window $\mathcal{W}_t$, intervention counters, and absorbing fallback flag $f_{\mathrm{fb}}\in\{0,1\}$. Transition operator $F$ governs online execution:
\begin{equation}
  (z_{t+1}, a_{[f_t,f_{t+1})}) = F(z_t, \bar{\Obs}_{t:t+1}, x, \theta, r_k, \sigma_{\mathrm{corr}}, \xi_t),
  \label{eq:online-update}
\end{equation}
where $a_{[f_t,f_{t+1})}$ is the slewed linear and angular wheel command trajectory. Offline, given coordinate-free failure summaries $\mathcal{D}_k$ and private stall traces $\mathcal{T}_k$ gathered on diagnostic routes $\mathcal{U}_{\mathrm{diag}}$ under generator state $\zeta_k$, proposer $\Phi$ synthesizes candidate parameter patches compiled by $\mathrm{Compile}$ into $\Rules\cup\{\bot\}$ and filtered sequentially by four-stage safety cascade $\mathcal{V}$ on $\mathcal{T}_k$ and disjoint selection routes $\mathcal{U}_{\mathrm{sel}}$:
\begin{equation}
  r_{k+1} = \mathcal{V}\bigl(r_k, \Phi(r_k, \mathcal{D}_k, \zeta_k), \mathrm{Compile}, \mathcal{T}_k, \mathcal{U}_{\mathrm{sel}}\bigr).
  \label{eq:offline-update}
\end{equation}
Wiping $z_t$ at the end of every run prevents memorizing room coordinates across buildings, ensuring that only symbolic recovery wisdom $r_k$ carries forward.

\subsection{Physical Memory Graph}
Lexical unnesting extracts target landmark noun phrases directly from instruction $x$. Adaptive horizon module $\chi_t$ selects depth range $d_{\max}\in\{6,12,18\}\,\mathrm{m}$ according to scene geometry and superlative cues, expanding from $6\,\mathrm{m}$ interiors to $12\,\mathrm{m}$ open bays and $18\,\mathrm{m}$ long superlative corridors while applying metric aspect-ratio filtering to doorways (depth schedule in Supplementary Appendix~B.1). For each 2D detection with pixel center $(u_x,u_y)$ and detector confidence $\hat{q}_i\in(0,1]$, a two-stage central-crop depth filter discards sparse boxes and extracts robust median depth $\hat{d}\in[0.3\,\mathrm{m},d_{\max}]$. Using world camera pose $T_{c,\mathrm{cap}}^w=T_{\mathrm{cap}}T_c^b$, homogeneous world coordinate $\tilde{p}^w$ and 3D landmark observation $\hat{p}_i\in\mathbb{R}^3$ are obtained via:
\begin{equation}
  \tilde{p}^w = T_{c,\mathrm{cap}}^w \begin{bmatrix} \hat{d} K^{-1} [u_x, u_y, 1]^\top \\ 1 \end{bmatrix}, \qquad \hat{p}_i = (\tilde{p}^w)_{1:3}.
  \label{eq:world-position}
\end{equation}
At each perception tick, greedy nearest-neighbor association within $0.75\,\mathrm{m}$ matches $\hat{p}_i$ to an existing category node $v_i \in V_t$ (incrementing view count $n_i^+ = n_i + 1$) or initializes a new node $(\mu_i, q_i, n_i) \leftarrow (\hat{p}_i, \hat{q}_i, 1)$, while plural landmarks pool spatial support across neighboring instances. Defining accumulated weight $\lambda_i$, incoming observation weight $\hat{\lambda}_i$, and positive stability floor $\eta_1{=}10^{-6}$, node centroid $\mu_i^+\in\mathbb{R}^3$ and fused confidence $q_i^+\in(0,1]$ update recursively as:
\begin{equation}
  \lambda_i = \max(q_i n_i, \eta_1), \qquad \hat{\lambda}_i = \max(\hat{q}_i, \eta_1),
  \label{eq:fusion-weights}
\end{equation}
\begin{equation}
  \mu_i^+ = \frac{\lambda_i \mu_i + \hat{\lambda}_i \hat{p}_i}{\lambda_i + \hat{\lambda}_i}, \qquad q_i^+ = 1 - (1 - q_i)(1 - \hat{q}_i).
  \label{eq:fusion}
\end{equation}
Multi-view fusion damps single-frame depth noise while preserving landmarks indefinitely after they leave the camera frustum, simultaneously updating planar occupancy grid $\mathcal{M}_t$ with local obstacle rays and relational graph edges $E_t$.

\begin{figure*}[!t]
  \centering
  \includegraphics[width=0.87\textwidth]{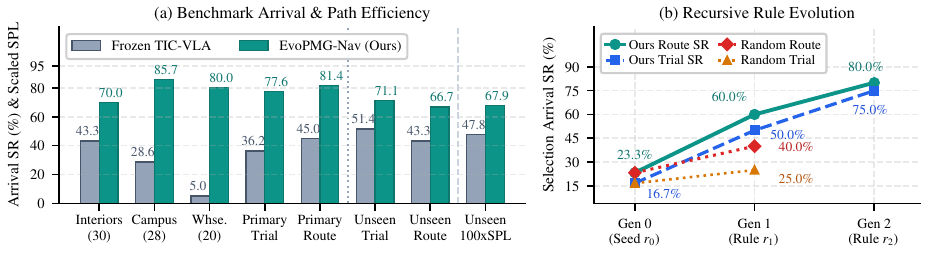}
  \caption{Quantitative benchmark and recursive evolution results. (a) Arrival rate comparison across primary building domains, overall primary trials and routes, and zero-shot unseen routes alongside scaled $\mathrm{SPL}_{\mathrm{Euclid}}$ ($\times 100$). (b) Monotonic two-generation recursive rule evolution on obstructed selection scenarios $\mathcal{U}_{\mathrm{sel}}$ relative to random parameter search.}
  \label{fig:quant-results}
\end{figure*}

\subsection{Manhattan Goal Field}
Long indoor hallways bordered by asymmetric side lobbies skew free-space principal axes away from the true corridor direction because open bays introduce large lateral variance. Orthogonal wall surfaces, by contrast, remain invariant across junctions. When corridor guidance is active ($\sigma_{\mathrm{corr}}{=}1$), EvoPMG-Nav estimates dominant Manhattan wall angle $\theta_{\mathrm{wall}}\in[0,\pi/2)$ \cite{furukawa2009manhattan} over angular grid $\Psi$ by maximizing squared occupancy histograms $H_\parallel(m,\psi)$ and $H_\perp(m,\psi)$ projected across spatial bins $m\in\mathbb{Z}$ along orthogonal unit vectors $(\cos\psi,\sin\psi)^\top$ and $(-\sin\psi,\cos\psi)^\top$:
\begin{equation}
  \theta_{\mathrm{wall}} = \arg\max_{\psi \in \Psi} \sum_{m \in \mathbb{Z}} \Bigl( H_\parallel(m, \psi)^2 + H_\perp(m, \psi)^2 \Bigr).
  \label{eq:wall-dir}
\end{equation}
Denoting angle wrapping into $[-\pi,\pi)$ by $\mathrm{wrap}(\cdot)$ and nearest-integer rounding by $\mathrm{round}(\cdot)$, nominal reference heading $\psi_{\mathrm{ref}}$ snaps cleanly to the nearest cardinal wall axis $\psi_{\mathrm{leg}}$ prior to target latching:
\begin{equation}
  \psi_{\mathrm{leg}} = \mathrm{wrap}\!\left(\theta_{\mathrm{wall}} + \frac{\pi}{2}\,\mathrm{round}\!\left(\frac{\mathrm{wrap}(\psi_{\mathrm{ref}} - \theta_{\mathrm{wall}})}{\pi / 2}\right)\right).
  \label{eq:wall-snap}
\end{equation}

To prevent premature latching onto early distractors before completing instructed turns or passing intermediate landmarks, sequential gate $g_{\mathrm{seq}}$ holds latching closed until turn and pass-by checkpoints are satisfied. Once $g_{\mathrm{seq}}$ opens around a stable target anchor with planar centroid $\bar{\mu}^{xy}$, EvoPMG-Nav samples a polar Stopping-Pose Lattice of $B_\rho{=}5$ concentric shells ($\rho_b \in [1.0,3.0]\,\mathrm{m}$, $b\in\{1,\dots,B_\rho\}$) across $J{=}12$ angular sectors ($j\in\{0,\dots,J{-}1\}$) at sector angles $\phi_j$:
\begin{equation}
  c_{b,j}^{xy} = \bar{\mu}^{xy} + \rho_b (\cos\phi_j, \sin\phi_j)^\top, \quad \phi_j = \frac{2\pi j}{J},
  \label{eq:goal-field}
\end{equation}
stamping each candidate $c_{b,j}$ with inward-facing yaw and anchor identity. Each candidate is screened for $2.0\,\mathrm{m}$ goal proximity, inflated obstacle clearance in $\mathcal{C}_{\mathrm{pose}}^{\mathrm{snap}}$, and collision-free path existence via line-of-sight or 8-connected A* search over $\mathcal{M}_t$, committing the top-ranked reachable pose $c_{\mathrm{cur}}$ and locking its anchor identity within the active latch epoch (formal guarantees in Supplementary Appendix~A).

\subsection{Stagnation Recovery Executor}
During online execution, a terminal distance hysteresis gate hands control smoothly from reactive VLA exploration to A* waypoint pursuit along active route $\pi_t$, while immediately returning permanent control to the frozen VLA ($f_{\mathrm{fb}}\leftarrow 1$) within one $0.10\,\mathrm{s}$ query step if $c_{\mathrm{cur}}$ ever loses obstacle clearance. While pursuing active waypoint $w_{j_t}\in\mathbb{R}^2$ from planar robot position $p_t^{xy}\in\mathbb{R}^2$, sliding window $\mathcal{W}_t$ tracks remaining distance $d_t$ and forward progress $\Delta d_{t,W}$ over rule horizon $W$ relative to historical distance $d_{t_0}$ recorded $W$ seconds earlier:
\begin{equation}
  d_t = \|p_t^{xy} - w_{j_t}\|_2, \qquad \Delta d_{t,W} = d_{t_0} - d_t.
  \label{eq:progress}
\end{equation}
When $\Delta d_{t,W}$ falls below progress threshold $\epsilon$ (after a one-window exemption for pure in-place rotation), the executor declares $\NP$ and increments stall counter $n_F(c_{\mathrm{cur}})$. While total interventions remain below cap $B{=}4$, rule $r_k$ invokes the first admissible recovery operator in its priority ordering over $\{\RP,\SW\}$. Operator $\RP$ recomputes an updated A* path around newly observed obstacles while pose replans $n_{\mathrm{pose}}(c_{\mathrm{cur}})$ remain below $N_{\mathrm{rep}}$, incorporating any deferred anchor centroid refinement $\hat{\mu}_{\mathrm{def}}$. Operator $\SW$ transitions to a new unobstructed, non-cooling viewpoint $c \in \mathcal{C}_{\mathrm{elig}}$ around the same target anchor (up to switch cap $B_S$), maximizing utility score $S(c)$:
\begin{equation}
  S(c) = \alpha s_C(c) + \beta s_A(c) - \gamma \frac{L(c)}{\max(1\,\mathrm{m}, L_{\max})} - \delta n_F(c),
  \label{eq:candidate-score}
\end{equation}
where non-negative weights $(\alpha,\beta,\gamma,\delta)$ balance spatial-constraint satisfaction $s_C(c)\in[0,1]$, cosine approach alignment $s_A(c)\in[0,1]$, A* detour path length $L(c)$ normalized by pool maximum $L_{\max}$, and Attempt Memory stall penalty $\delta n_F(c)$. If all $B$ recovery attempts are exhausted, $f_{\mathrm{fb}}\leftarrow 1$ hands control cleanly back to the VLA.

\begin{table}[!t]
\centering
\caption{Recursive self-improvement across two evolution generations on obstructed selection scenarios $\mathcal{U}_{\mathrm{sel}}$ ($n{=}12$, full proposal ledger in Supplementary Table~S3).}
\label{tab:rsi-evolution}
\footnotesize
\setlength{\tabcolsep}{2.1pt}
\begin{tabular}{@{}lccccc@{}}
\toprule
\textbf{Evolution Stage} & \textbf{Runs} & \textbf{Solved} & \textbf{Trial (\%)} & \textbf{Route (\%)} & \textbf{$\mathrm{SPL}_{\mathrm{Euc.}}$ $\uparrow$} \\
\midrule
Seed Rule $r_0$ & 0 & 2/12 & 16.7 & 23.3 & 0.120 \\
Random Search (Gen-1) & 65 & 3/12 & 25.0 & 40.0 & 0.239 \\
EvoPMG-Nav Gen-1 ($r_1$) & 65 & 6/12 & 50.0 & 60.0 & 0.357 \\
\textbf{EvoPMG-Nav Gen-2 ($r_2$)} & \textbf{130} & \textbf{9/12} & \textbf{75.0} & \textbf{80.0} & \textbf{0.452} \\
\bottomrule
\end{tabular}
\end{table}

\begin{table}[!t]
\centering
\caption{Zero-shot generalization to nine unseen routes ($39$ scenarios) comparing the evolved EvoPMG-Nav wrapper against frozen TIC-VLA across completed runs and the full benchmark.}
\label{tab:heldout-test}
\footnotesize
\setlength{\tabcolsep}{1.85pt}
\begin{tabular}{@{}llccccc@{}}
\toprule
\textbf{Method} & \textbf{Protocol} & \textbf{Solved} & \textbf{Trial} & \textbf{Route} & \textbf{NE $\downarrow$} & \textbf{$\mathrm{SPL}_{\mathrm{Euc.}}$ $\uparrow$} \\
\midrule
TIC-VLA (Frozen) & Completed & 19/37 & 51.4 & 43.3 & 14.98 & 0.478 \\
\textbf{EvoPMG-Nav (Ours)} & \textbf{Completed} & \textbf{27/38} & \textbf{71.1} & \textbf{66.7} & \textbf{14.84} & \textbf{0.679} \\
\midrule
TIC-VLA (Frozen) & All 39 & 19/39 & 48.7 & 42.2 & 14.98 & 0.454 \\
\textbf{EvoPMG-Nav (Ours)} & \textbf{All 39} & \textbf{27/39} & \textbf{69.2} & \textbf{66.7} & \textbf{14.84} & \textbf{0.662} \\
\bottomrule
\end{tabular}
\end{table}

\subsection{Recursive Rule Evolution}
Manual tuning of recovery thresholds across diverse obstacle geometries is brittle \cite{fu2026neuropareto}. We therefore define declarative rule space $\Rules$ over 11 coordinate-free parameters: stall window $W$, progress floor $\epsilon$, operator priority over $\{\RP,\SW\}$, replan cap $N_{\mathrm{rep}}$, switch flag, cooldown $\tau_{\mathrm{cool}}$, switch cap $B_S$, and scoring weights $(\alpha,\beta,\gamma,\delta)$, protected by immutable obstacle-clearance, reachability, and $B{=}4$ safety locks (Supplementary Appendix~C). In each offline generation, proposer $\Phi$ inspects coordinate-free stall summaries $\mathcal{D}_k$ from diagnostic routes $\mathcal{U}_{\mathrm{diag}}$ and proposes candidate parameter patches screened sequentially by four-stage cascade $\mathcal{V}$. Stage~1 validates parameter ranges, safety locks, and coordinate-free syntax. Stage~2 runs synthetic decoy, payload, fallback-lease, and map-reset contracts. Stage~3 replays historical stall traces $\mathcal{T}_k$ to eliminate $A{\to}B{\to}A$ viewpoint oscillation before physics simulation. Stage~4 executes closed-loop 3D rollouts on disjoint selection routes $\mathcal{U}_{\mathrm{sel}}$, promoting a candidate rule only if it incurs zero new simulator crashes, zero invalid-pose ticks, and strict improvement both macro-wide and across multiple selection routes.

\section{Experiments}
\label{sec:experiments}

\subsection{Experimental Setup}
We evaluate closed-loop 3D navigation on the DynaNav benchmark \cite{huang2026ticvla} in NVIDIA Isaac Sim across four large-scale buildings (\emph{Hospital}, \emph{Office}, \emph{Outdoor Campus}, and \emph{Warehouse}) with complete per-mission map erasure and shared camera, odometry, and start-pose configurations (detailed split tables in Supplementary Appendix~D). We compare EvoPMG-Nav against frozen \emph{TIC-VLA} \cite{huang2026ticvla} (powered by InternVL3-1B \cite{zhu2025internvl3}), fixed-horizon \emph{Detector + PMG} \cite{liu2023groundingdino}, \emph{Single-Frame PMG} without out-of-view persistence, \emph{Free-Space PCA} corridor steering, \emph{Uncalibrated Lateral Switch}, and \emph{Random Parameter Search}. Given binary arrival indicator $\hat{S}_i \in \{0,1\}$ within benchmark goal radius $r_i^{\mathrm{goal}}$ over scenario set $\mathcal{P}$ and route family set $\mathcal{U}_+$ (with per-route scenarios $\mathcal{P}_u$), we measure Trial Success Rate and Macro Route Success Rate:
\begin{equation}
  \mathrm{SR}_{\mathrm{trial}} = \frac{1}{|\mathcal{P}|}\sum_{i \in \mathcal{P}} \hat{S}_i, \quad
  \mathrm{SR}_{\mathrm{route}} = \frac{1}{|\mathcal{U}_+|}\sum_{u \in \mathcal{U}_+}\frac{1}{|\mathcal{P}_u|}\sum_{i \in \mathcal{P}_u} \hat{S}_i,
\label{eq:metrics}
\end{equation}
together with Navigation Error (NE, m) and Euclidean-reference path efficiency $\mathrm{SPL}_{\mathrm{Euclid}} = \frac{1}{|\mathcal{P}|}\sum_{i \in \mathcal{P}} \hat{S}_i \,\ell_i / \max(p_i, \ell_i, \eta_0)$ for planar start-to-goal distance $\ell_i$, executed path length $p_i$, and $\eta_0{=}10^{-6}\,\mathrm{m}$.

\begin{table}[!t]
\centering
\caption{Core module and depth-horizon ablations (per-route counts and grounding timings in Supplementary Tables~S2 and S5, where SPL$^\dagger$ in Group~C denotes target-subset $\mathrm{SPL}_{\mathrm{Euclid}}$).}
\label{tab:ablations-core}
\footnotesize
\setlength{\tabcolsep}{2.2pt}
\begin{tabular}{@{}lcccc@{}}
\toprule
\textbf{Ablation Configuration} & \textbf{Solved} & \textbf{Trial (\%)} & \textbf{Route (\%)} & \textbf{SPL $\uparrow$} \\
\midrule
(A) w/o Stagnation Recovery & 4/24 & 16.7 & 33.3 & 0.167 \\
(A) Uncalibrated Lateral Switch & 6/24 & 25.0 & 40.0 & 0.226 \\
\textbf{(A) EvoPMG-Nav Recovery} & \textbf{11/24} & \textbf{45.8} & \textbf{56.7} & \textbf{0.427} \\
\midrule
(B) Fixed 6\,m Depth Horizon & 17/58 & 29.3 & 32.9 & 0.279 \\
(B) Single-Frame PMG & 40/58 & 69.0 & 72.1 & 0.653 \\
\textbf{(B) Persistent 3D PMG} & \textbf{45/58} & \textbf{77.6} & \textbf{81.4} & \textbf{0.709} \\
\midrule
(C) w/o Door Geometry Filter & 36/58 & 62.1 & 68.6 & 0.605$^\dagger$ \\
(C) w/o Sequential Pass-By Gate & 41/58 & 70.7 & 67.1 & 0.804$^\dagger$ \\
(C) w/o Plural Clustering & 41/58 & 70.7 & 75.7 & 0.820$^\dagger$ \\
(C) w/o Synonym Expansion & 42/58 & 72.4 & 77.1 & 0.844$^\dagger$ \\
\textbf{(C) Full 3D Grounding} & \textbf{45/58} & \textbf{77.6} & \textbf{81.4} & \textbf{0.969$^\dagger$} \\
\bottomrule
\end{tabular}
\end{table}

\begin{table}[!t]
\centering
\caption{Manhattan Goal Field corridor guidance comparison across multi-intersection hallway and aisle missions ($n{=}20$).}
\label{tab:corridor}
\footnotesize
\setlength{\tabcolsep}{2.2pt}
\begin{tabular}{@{}lccccc@{}}
\toprule
\textbf{Corridor Strategy} & \textbf{Solved} & \textbf{Hallway} & \textbf{SR (\%)} & \textbf{NE $\downarrow$} & \textbf{$\mathrm{SPL}_{\mathrm{Euc.}}$ $\uparrow$} \\
\midrule
TIC-VLA (Frozen) & 3/20 & 2/10 & 15.0 & 24.76 & 0.090 \\
Free-Space PCA & 5/20 & 2/10 & 25.0 & 14.48 & 0.160 \\
w/o Corridor Guide & 7/20 & 1/10 & 35.0 & 27.48 & 0.192 \\
\textbf{Manhattan Snap (Ours)} & \textbf{13/20} & \textbf{10/10} & \textbf{65.0} & \textbf{8.67} & \textbf{0.530} \\
\bottomrule
\end{tabular}
\end{table}

\subsection{Comparison with State-of-the-Art}
Table~\ref{tab:main-sota} and Fig.~\ref{fig:quant-results}a demonstrate that EvoPMG-Nav outperforms frozen TIC-VLA and fixed-horizon Detector + PMG across all four building groups. Overall, EvoPMG-Nav boosts macro Route SR by 36.4 percentage points from 45.0\% to 81.4\%, raises Trial SR from 36.2\% to 77.6\%, cuts Navigation Error by $4.43\,\mathrm{m}$, and more than doubles $\mathrm{SPL}_{\mathrm{Euclid}}$ from $0.341$ to $0.709$. Improvements span narrow interior offices (rising from 20.0\% to 55.0\%) and scale dramatically in expansive industrial warehouses (surging from 5.0\% to 80.0\%), where adaptive depth scaling and persistent 3D fusion prevent distant landmarks from vanishing outside the visual buffer during long approaches.

\begin{figure*}[!t]
  \centering
  \includegraphics[width=0.84\textwidth]{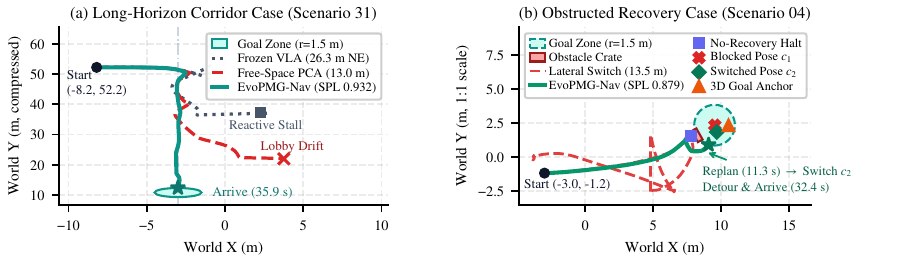}
  \caption{Closed-loop $10\,\mathrm{Hz}$ trajectory case studies in Isaac Sim (trajectory details in Supplementary Appendix~E.2). (a) Long-horizon office corridor (Scenario~31): Manhattan wall snapping holds the orthogonal hallway axis cleanly into the destination room, preventing the lobby drift of Free-Space PCA and reactive stalling of Frozen TIC-VLA. (b) Obstructed hospital approach (Scenario~04): when a crate blocks initial stopping pose $c_1$, No-Recovery halts and Lateral Switch fails to converge, whereas EvoPMG-Nav replans, switches to clear viewpoint $c_2$, and arrives smoothly.}
  \label{fig:qualitative}
\end{figure*}

\subsection{Recursive Rule Evolution Analysis}
Table~\ref{tab:rsi-evolution} and Fig.~\ref{fig:quant-results}b trace two generations of offline recursive self-improvement on obstructed selection scenarios $\mathcal{U}_{\mathrm{sel}}$ starting from an uncalibrated switch-first seed rule $r_0$ (23.3\% Route SR). Diagnosing from coordinate-free stall summaries that premature switching abandons viable paths before local A* detours are explored, Generation~1 promotes replan-first rule $r_1$, lifting Route SR to 60.0\% and outperforming equal-rollout Random Search by 20.0 percentage points. Generation~2 further refines per-pose replan caps, cooldown duration, and stall penalties ($r_1 \to r_2$), propelling $\mathcal{U}_{\mathrm{sel}}$ arrival to 75.0\% Trial SR, 80.0\% Route SR, and $0.452$ $\mathrm{SPL}_{\mathrm{Euclid}}$ while rejecting oscillating proposals at Stage~3 prior to simulation (Supplementary Table~S3).

Evaluating the evolved wrapper zero-shot on nine completely unseen routes in Table~\ref{tab:heldout-test} confirms strong cross-route generalization without a single gradient update. EvoPMG-Nav lifts unseen Route SR by 24.4 percentage points across all 39 planned test scenarios (42.2\% to 66.7\%) and improves Trial SR to 71.1\% across completed runs, while boosting $\mathrm{SPL}_{\mathrm{Euclid}}$ by over 42\% relative to frozen TIC-VLA ($0.478$ to $0.679$).

\subsection{Ablation Studies}
Tables~\ref{tab:ablations-core} and \ref{tab:corridor} verify the necessity of every core module, hyperparameter horizon, and structural prior (per-route counts and latency metrics in Supplementary Tables~S2 and S6, respectively). Under physical mid-route obstructions in Table~\ref{tab:ablations-core}A, removing stagnation recovery leaves the controller helpless behind blocked sectors (16.7\% Trial SR) and uncalibrated lateral switching recovers modestly (25.0\%), whereas EvoPMG-Nav's coordinated replan-and-switch recovery nearly triples Trial SR to 45.8\% and reaches 56.7\% Route SR ($0.427$ SPL). In Table~\ref{tab:ablations-core}B, restricting depth perception to a fixed $6\,\mathrm{m}$ horizon collapses Route SR to 32.9\%, and ablating multi-view persistence into Single-Frame PMG drops Route SR by 9.3 points while inflating target re-latching churn nearly ten-fold, confirming the value of adaptive persistent 3D fusion. Removing geometric door filtering, sequential pass-by gating, plural landmark clustering, or lexical synonym expansion in Table~\ref{tab:ablations-core}C reduces both benchmark arrival and target-subset $\mathrm{SPL}_{\mathrm{Euclid}}$ ($0.605$ to $0.969$). Along multi-intersection corridors in Table~\ref{tab:corridor}, Manhattan Wall Snap achieves 65.0\% overall arrival and solves all ten office hallway runs ($0.530$ SPL), decisively outperforming Free-Space PCA (25.0\%) and unguided pursuit (35.0\%). Crucially, symbolic Attempt Memory recovery executes in just $0.031\,\mathrm{ms}$ median CPU time per stall event and $0.138\,\mathrm{ms}$ per $10\,\mathrm{Hz}$ wrapper tick, adding less than $0.1\%$ overhead relative to $199.2\,\mathrm{ms}$ VLA inference with zero online LLM latency (Supplementary Table~S6).

\subsection{Trajectory Case Studies}
Fig.~\ref{fig:qualitative} visualizes representative closed-loop trajectories in Isaac Sim. Along the $42\,\mathrm{m}$ multi-junction office hallway of Scenario~31 (Fig.~\ref{fig:qualitative}a), wide side-lobby openings pull Free-Space PCA off axis and cause Frozen TIC-VLA to stall mid-corridor, whereas EvoPMG-Nav locks onto the Manhattan wall axis to enter the destination room directly ($0.932$ SPL). In obstructed hospital Scenario~04 (Fig.~\ref{fig:qualitative}b), once a mid-route crate blocks direct approach toward initial pose $c_1$, No-Recovery halts behind the obstacle and Lateral Switch wanders off course, whereas EvoPMG-Nav detects stagnation, switches cleanly to unobstructed sector $c_2$, and arrives with $0.879$ SPL.

\section{Conclusion}
\label{sec:conclusion}
We presented EvoPMG-Nav, a training-free spatial and decision memory framework that empowers frozen VLA navigation policies with persistent 3D Physical Memory Graphs, Manhattan wall-aligned goal fields, sub-millisecond Attempt Memory stagnation recovery, and recursive offline rule evolution. By decoupling transient room maps from coordinate-free symbolic recovery rules screened through a four-stage safety cascade, EvoPMG-Nav eliminates spatial and decision amnesia without gradient fine-tuning or online LLM latency, delivering substantial state-of-the-art gains across multi-room buildings, physical obstacle recovery, and zero-shot unseen routes in closed-loop 3D simulation.

\bibliographystyle{IEEEtran}
\bibliography{references_icme}

\begin{thebibliography}{10}
\providecommand{\url}[1]{#1}
\csname url@samestyle\endcsname
\providecommand{\newblock}{\relax}
\providecommand{\bibinfo}[2]{#2}
\providecommand{\BIBentrySTDinterwordspacing}{\spaceskip=0pt\relax}
\providecommand{\BIBentryALTinterwordstretchfactor}{4}
\providecommand{\BIBentryALTinterwordspacing}{\spaceskip=\fontdimen2\font plus
\BIBentryALTinterwordstretchfactor\fontdimen3\font minus
  \fontdimen4\font\relax}
\providecommand{\BIBforeignlanguage}[2]{{%
\expandafter\ifx\csname l@#1\endcsname\relax
\typeout{** WARNING: IEEEtran.bst: No hyphenation pattern has been}%
\typeout{** loaded for the language `#1'. Using the pattern for}%
\typeout{** the default language instead.}%
\else
\language=\csname l@#1\endcsname
\fi
#2}}
\providecommand{\BIBdecl}{\relax}
\BIBdecl

\bibitem{anderson2017vln}
P.~Anderson \emph{et~al.}, ``{Vision-and-Language Navigation: Interpreting
  Visually-Grounded Navigation Instructions in Real Environments},'' in
  \emph{Proc. CVPR}, 2018.

\bibitem{savva2019habitat}
M.~Savva \emph{et~al.}, ``{Habitat: A Platform for Embodied AI Research},'' in
  \emph{Proc. ICCV}, 2019.

\bibitem{brohan2023rt2}
A.~Brohan \emph{et~al.}, ``{RT-2: Vision-Language-Action Models Transfer Web
  Knowledge to Robotic Control},'' in \emph{Proc. CoRL}, 2023.

\bibitem{kim2024openvla}
M.~J. Kim \emph{et~al.}, ``{OpenVLA: An Open-Source Vision-Language-Action
  Model},'' in \emph{Proc. CoRL}, 2024.

\bibitem{huang2026ticvla}
Z.~Huang \emph{et~al.}, ``{TIC-VLA: A Think-in-Control Vision-Language-Action
  Model for Robot Navigation in Dynamic Environments},'' in \emph{Proc. ICML},
  2026, arXiv:2602.02459, DynaNav benchmark release.

\bibitem{wang2025memmamba}
Y.~Wang \emph{et~al.}, ``{MemMamba: Rethinking Memory Patterns in State Space
  Model},'' arXiv:2510.03279, 2025.

\bibitem{cheng2024mmpeft}
B.~Cheng and J.~Lu, ``{Multi-Modal Parameter-Efficient Fine-Tuning via Graph
  Neural Network},'' arXiv:2408.00290, 2024.

\bibitem{wang2026asa}
Y.~Wang \emph{et~al.}, ``{ASA: Training-Free Representation Engineering for
  Tool-Calling Agents},'' arXiv:2602.04935, 2026.

\bibitem{lu2026tte}
J.~Lu \emph{et~al.}, ``{Beyond Static Tools: Test-Time Tool Evolution for
  Scientific Reasoning},'' arXiv:2601.07641, 2026.

\bibitem{wu2026experience}
B.~Wu \emph{et~al.}, ``{From Experience to Skill: Multi-Agent Generative Engine
  Optimization via Reusable Strategy Learning},'' in \emph{Findings of ACL},
  2026.

\bibitem{anderson2018evaluation}
P.~Anderson \emph{et~al.}, ``{On Evaluation of Embodied Navigation Agents},''
  arXiv:1807.06757, 2018.

\bibitem{ahn2022saycan}
M.~Ahn \emph{et~al.}, ``{Do As I Can, Not As I Say: Grounding Language in
  Robotic Affordances},'' in \emph{Proc. CoRL}, 2022.

\bibitem{shah2022lmnav}
D.~Shah \emph{et~al.}, ``{LM-Nav: Robotic Navigation with Large Pre-Trained
  Models of Language, Vision, and Action},'' in \emph{Proc. CoRL}, 2022.

\bibitem{yokoyama2023vlfm}
N.~Yokoyama \emph{et~al.}, ``{VLFM: Vision-Language Frontier Maps for Zero-Shot
  Semantic Navigation},'' in \emph{Proc. ICRA}, 2024.

\bibitem{zhang2024navid}
J.~Zhang \emph{et~al.}, ``{NaVid: Video-Based VLM Plans the Next Step for
  Vision-and-Language Navigation},'' in \emph{Proc. RSS}, 2024.

\bibitem{zhu2025internvl3}
J.~Zhu \emph{et~al.}, ``{InternVL3: Exploring Advanced Training and Test-Time
  Recipes for Open-Source Multimodal Models},'' arXiv:2504.10479, 2025.

\bibitem{minderer2022owlvit}
M.~Minderer \emph{et~al.}, ``{Simple Open-Vocabulary Object Detection with
  Vision Transformers},'' in \emph{Proc. ECCV}, 2022.

\bibitem{liu2023groundingdino}
S.~Liu \emph{et~al.}, ``{Grounding DINO: Marrying DINO with Grounded
  Pre-Training for Open-Set Object Detection},'' in \emph{Proc. ECCV}, 2024.

\bibitem{minderer2023owlv2}
M.~Minderer \emph{et~al.}, ``{Scaling Open-Vocabulary Object Detection},'' in
  \emph{Proc. NeurIPS}, 2023.

\bibitem{bai2025qwen3vl}
S.~Bai \emph{et~al.}, ``{Qwen3-VL Technical Report},'' arXiv:2511.21631, 2025.

\bibitem{gao2024hypergraph}
Y.~Gao \emph{et~al.}, ``{Hypergraph-Based Multi-View Action Recognition Using
  Event Cameras},'' \emph{IEEE Trans. Pattern Anal. Mach. Intell.}, vol.~46,
  no.~10, pp. 6610--6622, 2024.

\bibitem{huang2022vlmaps}
C.~Huang \emph{et~al.}, ``{Visual Language Maps for Robot Navigation},'' in
  \emph{Proc. ICRA}, 2023.

\bibitem{jatavallabhula2023conceptfusion}
K.~M. Jatavallabhula \emph{et~al.}, ``{ConceptFusion: Open-Set Multimodal 3D
  Mapping},'' in \emph{Proc. RSS}, 2023.

\bibitem{gu2023conceptgraphs}
Q.~Gu \emph{et~al.}, ``{ConceptGraphs: Open-Vocabulary 3D Scene Graphs for
  Perception and Planning},'' in \emph{Proc. ICRA}, 2024.

\bibitem{werby2024hovsg}
A.~Werby \emph{et~al.}, ``{Hierarchical Open-Vocabulary 3D Scene Graphs for
  Language-Grounded Robot Navigation},'' in \emph{Proc. RSS}, 2024.

\bibitem{yin2024sgnav}
H.~Yin \emph{et~al.}, ``{SG-Nav: Online 3D Scene Graph Prompting for LLM-Based
  Zero-Shot Object Navigation},'' in \emph{Proc. NeurIPS}, 2024.

\bibitem{yin2025unigoal}
H.~Yin \emph{et~al.}, ``{UniGoal: Towards Universal Zero-Shot Goal-Oriented
  Navigation},'' in \emph{Proc. CVPR}, 2025.

\bibitem{yin2025gcvln}
H.~Yin \emph{et~al.}, ``{GC-VLN: Instruction as Graph Constraints for
  Training-Free Vision-and-Language Navigation},'' in \emph{Proc. CoRL}, 2025.

\bibitem{furukawa2009manhattan}
Y.~Furukawa \emph{et~al.}, ``{Manhattan-World Stereo},'' in \emph{Proc. CVPR},
  2009.

\bibitem{madaan2023selfrefine}
A.~Madaan \emph{et~al.}, ``{Self-Refine: Iterative Refinement with
  Self-Feedback},'' in \emph{Proc. NeurIPS}, 2023.

\bibitem{shinn2023reflexion}
N.~Shinn \emph{et~al.}, ``{Reflexion: Language Agents with Verbal Reinforcement
  Learning},'' in \emph{Proc. NeurIPS}, 2023.

\bibitem{wang2023voyager}
G.~Wang \emph{et~al.}, ``{Voyager: An Open-Ended Embodied Agent with Large
  Language Models},'' \emph{Trans. Mach. Learn. Res.}, 2024.

\bibitem{deepseek2024v3}
{DeepSeek-AI}, ``{DeepSeek-V3 Technical Report},'' arXiv:2412.19437, 2024.

\bibitem{ma2023eureka}
Y.~J. Ma \emph{et~al.}, ``{Eureka: Human-Level Reward Design via Coding Large
  Language Models},'' in \emph{Proc. ICLR}, 2024.

\bibitem{fu2026neuropareto}
R.~Fu \emph{et~al.}, ``{NeuroPareto: Calibrated Acquisition for Costly
  Many-Goal Search in Vast Parameter Spaces},'' arXiv:2602.03901, 2026.

\bibitem{lu2026fintoolbench}
J.~Lu \emph{et~al.}, ``{FinToolBench: Evaluating LLM Agents for Real-World
  Financial Tool Use},'' arXiv:2603.08262, 2026.

\end{thebibliography}

\clearpage
\twocolumn[
  \begin{@twocolumnfalse}
    \begin{center}
      {\fontsize{16.5}{20}\selectfont\bfseries Supplementary Material\par}
      \vspace{0.12in}
    \end{center}
  \end{@twocolumnfalse}
]
\setcounter{table}{0}
\setcounter{figure}{0}
\setcounter{equation}{0}
\renewcommand{\thetable}{S\arabic{table}}
\renewcommand{\thefigure}{S\arabic{figure}}
\renewcommand{\theequation}{S\arabic{equation}}
\appendix

\section{Theoretical execution guarantees}
\label{app:theory}

We establish controller-level contracts for the online recovery state machine (Main Section~3.4) across three distinct guarantee layers (explicitly separated from upstream open-vocabulary detector errors, optimistic unknown-grid assumptions, and continuous wheel braking dynamics): (1) authoritative discrete pose hard-validity snapshot $\mathcal{C}_{\mathrm{pose}}^{\mathrm{snap}} = \mathcal{C}_{\mathrm{pose}}(\PMG_t, \mathcal{M}_t, p_{\mathrm{obs}}^{xy})$ evaluating active faithful constraints $\mathcal{K}_{\mathrm{act}}(a){=}\{\texttt{near}(a,2.0\,\mathrm{m}), \texttt{reachable}(\text{hard})\}$ ($\rho_b{\geq}0.75\,\mathrm{m}$ standoff; hard \texttt{reachable} outside $0.45\,\mathrm{m}$-inflated boxes of $0.1\,\mathrm{m}$ $\mathcal{M}_t$; general relational/\texttt{non\_blocking} evaluators require \texttt{instruction\_program} mode and are inactive on the faithful anchor path), evaluated and cached (\texttt{hard\_valid}) at every $4\,\mathrm{Hz}$ perception tick ($p_{\mathrm{obs}}^{xy} \leftarrow p_f^{xy}$) and replaced by $\mathcal{C}_{\mathrm{pose}}(\PMG_t, \mathcal{M}_t, p_t^{xy})$ ($p_{\mathrm{obs}}^{xy} \leftarrow p_t^{xy}$) iff a deferred centroid-shift $\RP$ commits its shifted route (retaining the $4\,\mathrm{Hz}$ snapshot if the probe fails or is not committed), (2) discrete A*-reachable pool $\mathcal{C}_{\mathrm{valid}}(\PMG_t, \mathcal{M}_t, p_t^{xy}; \mathcal{C}_{\mathrm{pose}}^{\mathrm{snap}}) = \{c \in \mathcal{C}_{\mathrm{pose}}^{\mathrm{snap}} : \mathrm{Plan}(p_t^{xy}, c)\text{ usable}\} \subseteq \mathcal{C}_{\mathrm{pose}}^{\mathrm{snap}}$ requiring $\mathrm{Plan}(p_t^{xy}, c)$ ($\nu_{\mathrm{next}} \mathrel{+}= 1$) to return a usable route $\pi$ from live $p_t^{xy}$ (direct-visible shortcut if clear, else corner-free 8-connected A* on the $0.45\,\mathrm{m}$-inflated $0.5\,\mathrm{m}$ grid, coarsened $1.25\times$ above $24{,}000$ cells) under optimistic unknown space, and (3) multi-rate execution coupling $60\,\mathrm{Hz}$ bus gating (Line~[03a]: evaluating $\mathrm{excl}$, hysteresis $h_{\mathrm{term}}$, guarded waypoint advance across $w_{j_t}$, and route usability $\mathrm{rv} = \ind[h_{\mathrm{term}}{=}1 \land \mathrm{usable}(\pi_t)]$ live every frame $f$, publishing \texttt{NO\_PMG\_STUB} if $\mathrm{excl}{=}1$, and allowing $\mathrm{CORR}$ guide payloads exclusively pre-latch when $c_{\mathrm{cur}}{=}\bot \land f_{\mathrm{fb}}{=}0$) with $10\,\mathrm{Hz}$ motor-head target updates (Line~[03b]: every $6$ frames $= 0.10\,\mathrm{s}$ simulation time at $f{=}f_t$, reading frame $f_t$'s bus to overwrite held target command $a_{\mathrm{hold}}$ slewed across $[f_t, f_{t+1})$ at $0.5\times$ top speed to a $0.60\,\mathrm{m}$ positional stop radius without yaw servoing, prior to Lines~[04]--[11]).

\begin{proposition}[Finite Committed Recovery Interventions]\label{prop:finite-repairs}
Under atomic counter updates without mid-mission resets, finite horizon $F_{\max}$, total recovery cap $B \in \mathbb{N}$, switch cap $B_S \leq B$, $60\,\mathrm{Hz}$ bus gating (Algorithm~1 Line~[03a]), $10\,\mathrm{Hz}$ motor-head target overwrite (Line~[03b], where $\mathrm{CORR}$ requires $c_{\mathrm{cur}}{=}\bot \land f_{\mathrm{fb}}{=}0$), and absorbing fallback mode ($f_{\mathrm{fb}} = 1$ with re-entry disabled), if every A* query over finite grid $\mathcal{M}_t$ terminates in finite steps, the online executor commits at most $B$ recovery interventions ($\RP$ or $\SW$) and at most $B_S$ pose switches per mission; moreover, in persistent faithful mode: (a) when $c_{\mathrm{cur}} \neq \bot$ turns hard-invalid on a $4\,\mathrm{Hz}$ tick $f_0$ (Line~[02a]), Line~[02a] blocks $c_{\mathrm{cur}}$ while keeping $c_{\mathrm{cur}} \neq \bot$, Line~[03a] publishes \texttt{NO\_PMG\_STUB} for all frames $f' \in [f_0, F_{\max}]$, and whenever a subsequent $10\,\mathrm{Hz}$ query $t'$ exists within the horizon ($f_0 \leq f_{t'} \leq F_{\max}$, within $\leq 5$ frames $= 0.083\,\mathrm{s}$ simulation time), query $t'$ overwrites target command $a_{\mathrm{hold}} \leftarrow a_{\mathrm{cache}}^{\mathrm{VLA}}$ at Line~[03b] (even if $\sigma_{\mathrm{corr}}{=}1$) before Line~[05] sets $f_{\mathrm{fb}} \leftarrow 1$, with zero PMG overrides on any query $t'' \geq t'$ (slewing wheels toward VLA targets across all frames $f' \in [f_{t'}, F_{\max}]$); and (b) when Line~[05] or Line~[11] sets $f_{\mathrm{fb}} \leftarrow 1$ at the end of query $t$ (frame $f_t$), Line~[03a] publishes \texttt{NO\_PMG\_STUB} for all remaining frames $f' \in (f_t, F_{\max}]$ (vacuously if $f_t = F_{\max}$), and whenever $f_{t+1} \leq F_{\max}$ (within $\leq 6$ frames $= 0.10\,\mathrm{s}$ simulation time), query $t{+}1$ overwrites $a_{\mathrm{hold}} \leftarrow a_{\mathrm{cache}}^{\mathrm{VLA}}$ at Line~[03b], with zero PMG overrides on every query $t'' \geq t{+}1$ (slewing wheels toward VLA targets across all $f' \in [f_{t+1}, F_{\max}]$).
\end{proposition}
\begin{proof}
Define potential $V_t = B - n_{\mathrm{tot},t} \geq 0$. Initial latching, routine $\CT$ tracking, non-terminal modes ($h_{\mathrm{term}} = 0$), positional arrival holding ($\|p_t^{xy} - c_{\mathrm{cur}}^{xy}\|_2 \leq 0.60\,\mathrm{m}$), and temporary VLA passthrough queries (Line~[06], when $\mathrm{rv}^{\mathrm{bus}}{=}0$ while unblocked $c_{\mathrm{cur}} \in \mathcal{C}_{\mathrm{pose}}^{\mathrm{snap}}$ matches $(A_{\mathrm{latched}}, \Sigma_{\mathrm{latched}})$) leave $(n_{\mathrm{tot},t}, n_{\mathrm{sw},t})$ unchanged. Every committed $\RP$ or $\SW$ checks $n_{\mathrm{tot},t} < B$ and increments $n_{\mathrm{tot}}$, decreasing $V_t$ by $1$ ($\SW$ also checks $n_{\mathrm{sw},t} < B_S$ and increments $n_{\mathrm{sw}}$). For (a), in persistent faithful mode Line~[02a] blocks $c_{\mathrm{cur}}$ in $\mathcal{H}_t$ at $f_0$ while retaining $c_{\mathrm{cur}} \neq \bot$ (\texttt{hard\_valid} $= 0$) until Line~[05]; hence on $f_0$ and all remaining frames prior to query $t'$ (or through $F_{\max}$ if $f_{t'} > F_{\max}$), $\mathrm{excl} = 1$ (publishing \texttt{NO\_PMG\_STUB} at [03a]) and $c_{\mathrm{cur}} \neq \bot$ (excluding pre-latch $c_{\mathrm{cur}}{=}\bot$ $\mathrm{CORR}$ at [03b] even if $\sigma_{\mathrm{corr}}{=}1$). Whenever $f_{t'} \leq F_{\max}$ ($\leq 5$ frames later), Line~[03b] sets target source $a_{\mathrm{hold}} \leftarrow a_{\mathrm{cache}}^{\mathrm{VLA}}$ (\texttt{pmg\_override} $= 0$) before Line~[05] sets $f_{\mathrm{fb}} \leftarrow 1$ and releases $c_{\mathrm{cur}}$, with $f_{\mathrm{fb}}{=}1$ disabling both $\mathrm{PMG}$ and $\mathrm{CORR}$ across $[f_{t'}, F_{\max}]$. For (b), when [05] or [11] sets $f_{\mathrm{fb}} \leftarrow 1$ after query $t$'s [03b] at $f_t$, every remaining frame $f' \in (f_t, F_{\max}]$ executes [03a] with $f_{\mathrm{fb}}{=}1 \Rightarrow \mathrm{excl}{=}1$, publishing \texttt{NO\_PMG\_STUB} (while finishing at most the single $\leq 6$-frame hold if $f_{t+1} > f_t$); whenever $f_{t+1} \leq F_{\max}$, query $t{+}1$'s [03b] reads $f_{\mathrm{fb}}{=}1$ and sets target source $a_{\mathrm{hold}} \leftarrow a_{\mathrm{cache}}^{\mathrm{VLA}}$ at every query $t'' \geq t{+}1$ across $[f_{t+1}, F_{\max}]$.
\end{proof}

\begin{proposition}[Intra-Epoch Anchor-ID Invariance with Far-End Re-Grounding]\label{prop:identity}
In persistent mode (\texttt{recent\_frame\_only}${=}\text{False}$), a latch epoch $e{\geq}1$ spans from a [02b] latch ($n_{\mathrm{latch}}\mathrel{+}=1$, $(A_{\mathrm{latched}}, \Sigma_{\mathrm{latched}}){\neq}(\varnothing, \cdot)$) to mission end, fallback ($f_{\mathrm{fb}}{\leftarrow}1$), or [02a] far-end release (\texttt{relatch\_open()}, active iff \texttt{prefer\_far\_reground}${=}\text{True}$ on far-end clauses when \texttt{\_beats} finds $>10^{-9}$ lexical lead or tie with $\geq 1.0\,\mathrm{m}$ route progress). Within each active epoch ($c_{\mathrm{cur}}{\neq}\bot$), if $\mathrm{Sample}(\bar{\mu}, A, \Sigma)$ stamps $(A(c), \Sigma(c)){=}(A, \Sigma)$, $\mathrm{Plan}$ increments $\nu_{\mathrm{next}}\mathrel{+}=1$, [02a] shifts bind to $(A_{\mathrm{latched}}, \Sigma_{\mathrm{latched}})$, [05] sets $f_{\mathrm{fb}}{\leftarrow}1$ if $c_{\mathrm{cur}}$ is blocked, mismatches $(A_{\mathrm{latched}}, \Sigma_{\mathrm{latched}})$, or exits $\mathcal{C}_{\mathrm{pose}}^{\mathrm{snap}}$, and [09] plans via $\mathrm{Plan}(p_t^{xy}, \cdot)$, then $(A_{\mathrm{latched}}, \Sigma_{\mathrm{latched}})$ is invariant within epoch $e$ and every committed $\RP$/$\SW$ keeps $(A(c_{\mathrm{cur}}), \Sigma(c_{\mathrm{cur}})){=}(A_{\mathrm{latched}}, \Sigma_{\mathrm{latched}})$, excludes current, blocked, and cooling keys on $\SW$, and commits $c \in \mathcal{C}_{\mathrm{pose}}^{\mathrm{snap}}$ (live $p_t^{xy}$ on shifted $\RP$, $4\,\mathrm{Hz}$ $p_{\mathrm{obs}}^{xy}$ else) with usable $\pi'$ ($\nu(\pi'){>}\nu_t$) re-gated at [03a] ($\mathrm{ApplyPMG}_{t+1} \Rightarrow \neg\mathrm{excl}_{t+1} \land h_{\mathrm{term},t+1}{=}1 \land \mathrm{rv}_{t+1}{=}1$); if \texttt{prefer\_far\_reground}${=}\text{False}$, $n_{\mathrm{latch}}{\leq}1$ mission-wide.
\end{proposition}
\begin{proof}
Line~[00] sets $n_{\mathrm{latch}}{=}0, \nu_{\mathrm{next}}{=}0, \nu_0{=}0$. When [02b] opens epoch $e$ ($n_{\mathrm{latch}}{=}0$, or \texttt{relatch\_open()} under \texttt{prefer\_far\_reground}), it picks $c_{\mathrm{cur}} \in \mathcal{C}_{\mathrm{valid}}(\PMG_t, \mathcal{M}_t, p_f^{xy}; \mathcal{C}_{\mathrm{pose}}^{\mathrm{snap}})$ ($\nu_t{\geq}1$), stamps $(A_{\mathrm{latched}}, \Sigma_{\mathrm{latched}}){\neq}(\varnothing, \cdot)$, consumes any re-latch token, and sets $n_{\mathrm{latch}}\mathrel{+}=1$ (if \texttt{prefer\_far\_reground}${=}\text{False}$, \texttt{relatch\_open()} stays false, so $n_{\mathrm{latch}}{\leq}1$). While $c_{\mathrm{cur}}{\neq}\bot$ in epoch $e$, [02a] sets $\hat{\mu}_{\mathrm{def}}$ iff $(A_{\mathrm{def}}, \Sigma_{\mathrm{def}}){=}(A_{\mathrm{latched}}, \Sigma_{\mathrm{latched}})$ and $\|\bar{\mu}^{xy}{-}\bar{\mu}_{\mathrm{latched}}^{xy}\|_2{>}0.5\,\mathrm{m}$. At query $t$ in $e$, [05] checks $c_{\mathrm{cur}}{\in}\mathcal{C}_{\mathrm{pose}}^{\mathrm{snap}}$ and $(A(c_{\mathrm{cur}}), \Sigma(c_{\mathrm{cur}})){=}(A_{\mathrm{latched}}, \Sigma_{\mathrm{latched}})$, and [09]--[10] increment $\nu_{\mathrm{next}}$ ($\nu(\pi'){>}\nu_t$): shifted $\RP$ adopts $\mathcal{C}_{\mathrm{pose}}^{\mathrm{snap}}{\leftarrow}\mathcal{C}_{\mathrm{pose}}^{\mathrm{tmp}}$ at live $p_t^{xy}$ iff committed; existing-pose $\RP$ keeps $c_{\mathrm{cur}}{\in}\mathcal{C}_{\mathrm{pose}}^{\mathrm{snap}}$ with usable $\pi'$; $\SW$ picks $c^\star{\in}\mathcal{C}_{\mathrm{elig}}{\subseteq}\mathcal{C}_{\mathrm{valid}}\setminus\{c_{\mathrm{cur}}\}$ excluding current, blocked, and cooling keys. Line~[03a] re-gates $(\mathrm{excl}, h_{\mathrm{term}}, \mathrm{rv})$ across $(f_t, f_{t+1}]$, giving $\mathrm{ApplyPMG}_{t+1} \Rightarrow (\neg\mathrm{excl}_{t+1} \land h_{\mathrm{term},t+1}{=}1 \land \mathrm{rv}_{t+1}{=}1)$.
\end{proof}

Both contracts pass three suites ($0$ violations): (1) $500$ A* sequences ($125{,}000$ $4\,\mathrm{Hz}$ ticks, $902$ stalls, $606$ repairs [$296\RP, 310\SW$], $30{,}635$ \texttt{route\_valid=False} ticks, $21$ advances, $1{,}336$ turn ticks, $19{,}204$ post-fallback probes); (2) \texttt{EpisodeRig} fallback, turn-cap $W$, and $104$-tick suspension; and (3) two-chair far-end, \texttt{\_beats} ($0.99$ vs.\ $1.00\,\mathrm{m}$), and signature-tamper checks giving $n_{\mathrm{latch}}{=}1$ at \texttt{False}, 2 epochs ($n_{\mathrm{latch}}{=}2$, \texttt{far\_regrounds}${=}1$) at \texttt{True}, and immediate \texttt{FALLBACK\_VLA(hard\_invalid)} on tampered signatures. Across $112$ persistent Primary/Val/Test runs (plus $24$ blocked, $38$ corridor), \texttt{far\_regrounds}${=}0$, \texttt{re\_anchor\_count}${=}0$, and $n_{\mathrm{latch}}{\in}\{0,1\}$ ($0$ re-latches vs.\ $335$ \texttt{recent} latches).

\section{Algorithmic procedures}
\label{app:algorithms}

\subsection{Online navigation loop}
Algorithm~1 specifies the full 23-register initialization and multi-rate schedule ([00]--[11]; Main Paper (1) groups these 23 registers into $z_t = (\mathcal{S}_t^{\mathrm{map}}, \mathcal{H}_t, \mathcal{B}_t^{\mathrm{VLA}}, \mathcal{C}_t^{\mathrm{ctrl}}, \mathcal{N}_t^{\mathrm{cap}})$ and folds $\bar{\Obs}_{t:t+1}$ and slewed actions $a_{[f_t,f_{t+1})}$ between $10\,\mathrm{Hz}$ queries $t$ and $t{+}1$). On \emph{every} $60\,\mathrm{Hz}$ frame $f$, Line~[03a] computes the 17-key \texttt{TICVLA\_PMG\_*} bus (\texttt{GOAL\_\{X,Y,Z,DISTANCE,YAW\}}, \texttt{SCORE}, \texttt{HARD\_VALID}, \texttt{STABLE}, \texttt{WAYPOINT\_\{X,Y,Z,INDEX\}}, \texttt{ROUTE\_\{LENGTH,ENABLED,VALID,REASON\}}, \texttt{DIAGNOSTIC\_ONLY}; publishing \texttt{NO\_PMG\_STUB} if $\mathrm{excl}{=}1$, or pre-latch $\mathrm{CORR}$ guide fields only when $c_{\mathrm{cur}}{=}\bot \land f_{\mathrm{fb}}{=}0 \land \sigma_{\mathrm{corr}}{=}1$). On $10\,\mathrm{Hz}$ query frames $f{=}f_t$ (every $6$ frames), Line~[03b] reads frame $f_t$'s bus to overwrite target $a_{\mathrm{hold}}$ before Lines~[04]--[11] update $(c_{\mathrm{cur}}, \pi_t, f_{\mathrm{fb}})$ for frame $f_t{+}1$ and query $t{+}1$. Route $\pi = (w_0, \dots, w_{K-1})$ is \emph{usable} for key $\kappa$ iff it targets $\kappa$, is A*-reachable on the $0.45\,\mathrm{m}$-inflated $0.5\,\mathrm{m}$ grid with finite $L(\pi) \geq 0$ and $K \geq 1$ finite waypoints ($w_{K-1} = c^{xy}$, plus sentinel index $j_t = K$ with $w_K \triangleq c^{xy}$ once all $K$ waypoints are consumed; $0.35\,\mathrm{m}$ escape on $w_0$ from inflated cells, four segment guards holding $j_t$ before advancing to $w_{j_t+1}$ without dropping $\mathrm{rv}$). Pursuit tracks $(x,y)$ waypoints at $0.5\times$ top speed to a $0.60\,\mathrm{m}$ positional stop ($a_t^{\mathrm{PMG}}(\pi_t) = (0,0)$ and \texttt{pmg\_control\_applied} $= 0$ once $j_t = K \land \|p_t^{xy} - c_{\mathrm{cur}}^{xy}\|_2 \leq 0.60\,\mathrm{m}$, holding position under zero wheel command rather than handing control back to VLA).

\begin{quote}\footnotesize
\noindent\textbf{Algorithm 1: Online Spatial-Memory Navigation}\par
\noindent\emph{Input:} Instruction $x$, frozen VLA $\theta$, locked rule $r_k$, corridor flag $\sigma_{\mathrm{corr}} \in \{0,1\}$.\par
\noindent [00] Initialize $\PMG_0, \mathcal{M}_0, \mathcal{H}_0, \mathcal{W}_0, \mathcal{C}_{\mathrm{pose}}^{\mathrm{snap}} \leftarrow \varnothing$, $\mathcal{B}_0^{\mathrm{VLA}} \leftarrow (I_0, T_0)^{60}$, $\chi_0 \leftarrow (d_{\max}{=}6\,\mathrm{m}, \text{unlatched})$, $g_{\mathrm{seq}} \leftarrow \ind[\text{no affirmative turn/ordinal in }x]$, $a_{\mathrm{cache}}^{\mathrm{VLA}} \leftarrow (0,0)$, $a_{\mathrm{hold}} \leftarrow (0,0)$, $a_{\mathrm{exec},0} \leftarrow (0,0)$, $m_0 \leftarrow \mathrm{VLA}$, $h_{\mathrm{term}} \leftarrow 0$, $\tau_{\mathrm{ex}} \leftarrow \bot$, $c_{\mathrm{cur}} \leftarrow \bot$, $\hat{\mu}_{\mathrm{def}} \leftarrow \bot$, $\pi_0 \leftarrow \bot$, $\kappa_w \leftarrow \bot$, $n_{\mathrm{latch}} \leftarrow 0$, $\nu_{\mathrm{next}} \leftarrow 0$ (plan-call ID), $\nu_0 \leftarrow 0$, $n_{\mathrm{tot}} \leftarrow 0$, $n_{\mathrm{sw}} \leftarrow 0$, $\tau_{\mathrm{sw}}^{\mathrm{last}} \leftarrow -\infty$, $f_{\mathrm{fb}} \leftarrow 0$.\par
\noindent For each $60\,\mathrm{Hz}$ physics frame $f = 0, 1, \dots, F_{\max}$ at simulation time $\tau_f = f / 60$:\par
\noindent\hspace{0.40em}[01] Push $(I_f, T_f)$ into $\mathcal{B}_f^{\mathrm{VLA}}$; whenever an async VLA forward pass completes, update $a_{\mathrm{cache}}^{\mathrm{VLA}} \leftarrow (v^{\mathrm{VLA}}, \omega^{\mathrm{VLA}})$.\par
\noindent\hspace{0.40em}[02] \emph{If $f \bmod 15 = 0$ ($4\,\mathrm{Hz}$ perception tick $n = f/15 \in \{0,1,\dots\}$):} Update $\chi_t$ ($6\,\mathrm{m}$ until $8$ valid depth frames latch $d_{\max}\in\{6,12,18\}\,\mathrm{m}$; $18\,\mathrm{m}$ indoor iff superlative), $\mathcal{M}_t$ ($\upsilon_t$), $\theta_{\mathrm{wall}}$ (Main Paper (6)), gate $g_{\mathrm{seq}}$ ($55\,\mathrm{s}$ turn-stall escape; $2\,\mathrm{m}$/wall/stall/$60\,\mathrm{s}$ last-pass open; frozen open once $n_{\mathrm{latch}}{\geq}1$), and $\PMG_t$ using $T_{\mathrm{cap}}$ ($0.75\,\mathrm{m}$ 1-to-1 track match, $3.0\,\mathrm{m}$ plural support, Main Paper (3)--(5)); resample $\mathrm{Sample}(\bar{\mu}_{\mathrm{ref}}, A_{\mathrm{ref}}, \Sigma_{\mathrm{ref}})$ ($\bar{\mu}_{\mathrm{ref}}{=}\bar{\mu}$ pre-latch, $\bar{\mu}_{\mathrm{latched}}$ post-latch; $\varnothing$ if ungrounded) and cache $\mathcal{C}_{\mathrm{pose}}^{\mathrm{snap}} \leftarrow \mathcal{C}_{\mathrm{pose}}(\PMG_t, \mathcal{M}_t, p_f^{xy})$.\par
\noindent\hspace{0.85em}[02a] \emph{If $c_{\mathrm{cur}} \neq \bot$:} In \texttt{recent}-pruned mode, if $A_{\mathrm{latched}} \nsubseteq V_t$ or $c_{\mathrm{cur}} \notin \mathcal{C}_{\mathrm{pose}}^{\mathrm{snap}}$, block $c_{\mathrm{cur}}$ if hard-invalid and reset $(c_{\mathrm{cur}}, \pi_t, \hat{\mu}_{\mathrm{def}}, \tau_{\mathrm{ex}}) \leftarrow (\bot, \bot, \bot, \bot), h_{\mathrm{term}} \leftarrow 0, \mathcal{W}_t \leftarrow \varnothing$. In persistent mode, if \texttt{prefer\_far\_reground} holds on a far-end clause and a newly stabilized track gains $>10^{-9}$ lexical score or ties with $\geq 1.0\,\mathrm{m}$ route progress, release $(c_{\mathrm{cur}}, \pi_t) \leftarrow (\bot, \bot)$, increment \texttt{far\_regrounds}, and open \texttt{relatch\_open()}; else if $c_{\mathrm{cur}} \notin \mathcal{C}_{\mathrm{pose}}^{\mathrm{snap}}$, block $c_{\mathrm{cur}}$ in $\mathcal{H}_t$ while keeping $c_{\mathrm{cur}} \neq \bot$ (\texttt{hard\_valid} $\leftarrow 0$); else set $\hat{\mu}_{\mathrm{def}} \leftarrow (\bar{\mu}, A(\bar{\mu}), \Sigma(\bar{\mu}), \upsilon_t)$ iff live $\PMG_t$ matches $(A_{\mathrm{latched}}, \Sigma_{\mathrm{latched}})$ with $\|\bar{\mu}^{xy} - \bar{\mu}_{\mathrm{latched}}^{xy}\|_2 > 0.5\,\mathrm{m}$ (else $\bot$).\par
\noindent\hspace{0.85em}[02b] \emph{Else if $f_{\mathrm{fb}}{=}0$, $(n_{\mathrm{latch}}{=}0 \lor \text{relatch\_open()} \lor \text{recent\_frame})$, $g_{\mathrm{seq}}$ open, and stably observed $\bar{\mu}$ grounded ($A(\bar{\mu}){\neq}\varnothing$):} Probe unblocked, non-cooling, backoff-ready $\mathrm{Sample}(\bar{\mu}, A(\bar{\mu}), \Sigma(\bar{\mu})) \cap \mathcal{C}_{\mathrm{pose}}^{\mathrm{snap}}$ in $S_{\mathrm{init}}(c)$ order via $\pi_c = \mathrm{Plan}(p_f^{xy}, c)$ (updating exponential retry backoff on failed probes); keep $c_{\mathrm{cur}}{=}\bot$ if none is usable, else latch the first usable $(c^\star, \pi_{c^\star})$ with $n_{\mathrm{latch}} \mathrel{+}= 1$, consume \texttt{relatch\_open()}, and set $(A_{\mathrm{latched}}, \Sigma_{\mathrm{latched}}, \bar{\mu}_{\mathrm{latched}}) \leftarrow (A(\bar{\mu}), \Sigma(\bar{\mu}), \bar{\mu}), \pi_t \leftarrow \pi_{c^\star}, j_t \leftarrow 0, \nu_t \leftarrow \nu(\pi_{c^\star}), h_{\mathrm{term}} \leftarrow 0, \mathcal{W}_t \leftarrow \varnothing, \hat{\mu}_{\mathrm{def}} \leftarrow \bot, \tau_{\mathrm{ex}} \leftarrow \bot$.\par
\noindent\hspace{0.40em}[03a] \emph{$60\,\mathrm{Hz}$ bus gate (every frame $f$):} Set $\mathrm{excl} \leftarrow (f_{\mathrm{fb}}{=}1 \lor c_{\mathrm{cur}}{=}\bot \lor c_{\mathrm{cur}}\text{ blocked/cooling in }\mathcal{H}_t)$; if $c_{\mathrm{cur}}{=}\bot$, set $h_{\mathrm{term}} \leftarrow 0, \mathrm{rv} \leftarrow 0$, else update $d_{\mathrm{cand}} = \|p_f^{xy} - c_{\mathrm{cur}}^{xy}\|_2$ and $h_{\mathrm{term}} \leftarrow \ind[d_{\mathrm{cand}} \leq 11.0 \lor (h_{\mathrm{term}}{=}1 \land \mathrm{usable}(\pi_t) \land d_{\mathrm{cand}} \leq 12.0)]$, advancing $j_t \in \{0,\dots,K\}$ ($K{=}|\pi_t|, w_K{\triangleq}c_{\mathrm{cur}}^{xy}$) when $h_{\mathrm{term}}{=}1 \land \mathrm{usable}(\pi_t)$ while $j_t < K$ and $\|p_f^{xy} - w_{j_t}\|_2 \leq r_{\mathrm{wp}}$ ($r_{\mathrm{wp}}{=}0.875\,\mathrm{m}$, or globally $0.40\,\mathrm{m}$ when \texttt{turn\_gate}${=}\text{True}$; $0.35\,\mathrm{m}$ escape on $w_0$; if $j_t{+}1 < K$, requiring $p_f^{xy}$ free and $(p_f^{xy},w_{j_t}), (p_f^{xy},w_{j_t+1}), (w_{j_t},w_{j_t+1})$ unblocked on $\mathcal{M}_t$, else holding $j_t$), targeting $w_{j_t}$, and setting $\mathrm{rv} \leftarrow \ind[h_{\mathrm{term}}{=}1 \land \mathrm{usable}(\pi_t)]$. Publish pre-latch corridor guide if $f_{\mathrm{fb}}{=}0 \land c_{\mathrm{cur}}{=}\bot \land \sigma_{\mathrm{corr}}{=}1$ on an active corridor leg; else publish \texttt{NO\_PMG\_STUB} if $\mathrm{excl}{=}1$ ($h_{\mathrm{term}}^{\mathrm{bus}}{=}0, \mathrm{rv}^{\mathrm{bus}}{=}0$); else publish the 17-key \texttt{TICVLA\_PMG\_*} bus.\par
\noindent\hspace{0.40em}[03b] \emph{$10\,\mathrm{Hz}$ motor-head target overwrite \& wheel slew:} If $f = f_t = 7 + 6t$ (query $t \in \{0,1,\dots\}$, every $6$ frames $= 0.10\,\mathrm{s}$): if $\mathrm{excl}{=}0 \land h_{\mathrm{term}}{=}1 \land \mathrm{rv}{=}1$, set $m_t{=}\mathrm{PMG}$ and $a_{\mathrm{hold}} \leftarrow (0,0)$ (\texttt{pmg\_control\_applied} $\leftarrow 0$) if $j_t{=}K \land \|p_f^{xy} - c_{\mathrm{cur}}^{xy}\|_2 \leq 0.60\,\mathrm{m}$ else $a_{\mathrm{hold}} \leftarrow a_t^{\mathrm{PMG}}(\pi_t)$ (\texttt{pmg\_control\_applied} $\leftarrow 1$); else if $f_{\mathrm{fb}}{=}0 \land c_{\mathrm{cur}}{=}\bot \land \sigma_{\mathrm{corr}}{=}1$ on an active pre-latch corridor leg, set $m_t{=}\mathrm{CORR}$ and $a_{\mathrm{hold}} \leftarrow a_t^{\mathrm{PMG}}(\psi_{\mathrm{leg}})$; else set $a_{\mathrm{hold}} \leftarrow a_{\mathrm{cache}}^{\mathrm{VLA}}$ ($m_t{=}\mathrm{FALLBACK}$ if $f_{\mathrm{fb}}{=}1$ else $\mathrm{VLA}$, \texttt{pmg\_override} $= 0$). Slew low-level wheels toward $a_{\mathrm{hold}}$ on frame $f$.\par
\noindent\hspace{0.40em}[04] \emph{If frame $f = f_t$ completed motor-head query $t$ (at $\tau_t = \tau_f$, updating state for frame $f_t{+}1$ and query $t{+}1$):}\par
\noindent\hspace{0.85em}[05] \emph{Unconditional absorbing \& hard-validity guard:} If $f_{\mathrm{fb}} = 1$, continue. If $c_{\mathrm{cur}} \neq \bot$ and ($c_{\mathrm{cur}}$ is blocked in $\mathcal{H}_t$, $(A(c_{\mathrm{cur}}), \Sigma(c_{\mathrm{cur}})) \neq (A_{\mathrm{latched}}, \Sigma_{\mathrm{latched}})$, or $c_{\mathrm{cur}} \notin \mathcal{C}_{\mathrm{pose}}^{\mathrm{snap}}$), block $c_{\mathrm{cur}}$ in $\mathcal{H}_t$, clear $(\mathcal{W}_t, \tau_{\mathrm{ex}})$, set $f_{\mathrm{fb}} \leftarrow 1$, release $c_{\mathrm{cur}}, \pi_t \leftarrow \bot$, and continue (for $h_{\mathrm{term}} \in \{0,1\}$).\par
\noindent\hspace{0.85em}[06] \emph{Non-controllable / arrival / route-invalid reset:} If $c_{\mathrm{cur}} = \bot$, $h_{\mathrm{term}}^{\mathrm{bus}} = 0$, $\mathrm{rv}^{\mathrm{bus}} = 0$ (unusable or harness-blocked route while $c_{\mathrm{cur}} \in \mathcal{C}_{\mathrm{pose}}^{\mathrm{snap}}$, handing query $t$ to $a_{\mathrm{cache}}^{\mathrm{VLA}}$), $c_{\mathrm{cur}}$ is cooling, or $j_t{=}K \land \|p_t^{xy} - c_{\mathrm{cur}}^{xy}\|_2 \leq 0.60\,\mathrm{m}$ (positional stop hold), clear $\mathcal{W}_t$, set $\tau_{\mathrm{ex}} \leftarrow \bot$ ($f_{\mathrm{fb}} = 0$, zero cap-$B$ cost), and continue.\par
\noindent\hspace{0.85em}[07] \emph{Progress window ($W_{\mathrm{eff}}{=}\lceil 10W\rceil/10\,\mathrm{s}$ on $0.10\,\mathrm{s}$ queries, e.g., $W{=}3.518\,\mathrm{s} \mapsto 3.6\,\mathrm{s}$):} Set $\kappa_w = (c_{\mathrm{cur}}, \nu_t, j_t)$ (clearing $\mathcal{W}_t, \tau_{\mathrm{ex}} \leftarrow \bot$ if $\kappa_w$ changed or prior query had \texttt{pmg\_control\_applied} $= 0$), append $(\tau_t, d_t, v_t, \omega_t)$ to $\mathcal{W}_t$. If no $(\tau_{t_0}, d_{t_0}) \in \mathcal{W}_t$ has $\tau_t - \tau_{t_0} \geq W$, or $\Delta d_{t,W} \geq \epsilon$ (setting $\tau_{\mathrm{ex}} \leftarrow \bot$), continue.\par
\noindent\hspace{0.85em}[08] \emph{Turn-in-place exemption:} Else if $\geq 60\%$ of query samples in $[\tau_{t_0}, \tau_t]$ satisfy $|\omega_s| \geq 0.35\,\mathrm{rad/s}, |v_s| < 0.05\,\mathrm{m/s}$ and ($\tau_{\mathrm{ex}} = \bot$, setting $\tau_{\mathrm{ex}} \leftarrow \tau_t$, or $\tau_t - \tau_{\mathrm{ex}} < W$, quantized on $0.10\,\mathrm{s}$ queries), continue.\par
\noindent\hspace{0.85em}[09] \emph{$\NP$ operator selection:} Clear $\tau_{\mathrm{ex}} \leftarrow \bot$, increment $n_F(c_{\mathrm{cur}})$, set $\mathrm{opt} \leftarrow \bot, \mathcal{C}_{\mathrm{pose}}^{\mathrm{tmp}} \leftarrow \bot$. If $n_{\mathrm{tot}} < B$, pick the first admissible operator in $r_k$'s order over $\{\RP, \SW\}$: $\RP$ requires $n_{\mathrm{pose}}(c_{\mathrm{cur}}) < N_{\mathrm{rep}}$ and first tries $\hat{\mu}_{\mathrm{def}} \neq \bot$ ($(A_{\mathrm{def}}, \Sigma_{\mathrm{def}}){=}(A_{\mathrm{latched}}, \Sigma_{\mathrm{latched}})$) via $\mathcal{C}_{\mathrm{pose}}^{\mathrm{tmp}} = \mathcal{C}_{\mathrm{pose}}(\PMG_t, \mathcal{M}_t, p_t^{xy})$ on $\mathrm{Sample}(\bar{\mu}_{\mathrm{def}}, A_{\mathrm{def}}, \Sigma_{\mathrm{def}})$ to key-$(a_{\mathrm{id}}, b, j)$ pose $c_{\mathrm{cur}}' \in \mathcal{C}_{\mathrm{pose}}^{\mathrm{tmp}}$ via $\pi' = \mathrm{Plan}(p_t^{xy}, c_{\mathrm{cur}}')$ ($\nu(\pi') > \nu_t$); if $\hat{\mu}_{\mathrm{def}}{=}\bot$ or $(c_{\mathrm{cur}}', \pi')$ is invalid/unusable, $\RP$ drops $\mathcal{C}_{\mathrm{pose}}^{\mathrm{tmp}} \leftarrow \bot$ and falls back to planning $\pi' = \mathrm{Plan}(p_t^{xy}, c_{\mathrm{cur}})$ ($\nu(\pi') > \nu_t$) to frozen $c_{\mathrm{cur}} \in \mathcal{C}_{\mathrm{pose}}^{\mathrm{snap}}$; $\SW$ requires switch enabled, $n_{\mathrm{sw}} < B_S$, $\tau_t - \tau_{\mathrm{sw}}^{\mathrm{last}} \geq 4.0\,\mathrm{s}$, and non-empty unblocked, non-cooling, key-excluded same-anchor, same-signature $\mathcal{C}_{\mathrm{elig}} \subseteq \mathcal{C}_{\mathrm{valid}}(\PMG_t, \mathcal{M}_t, p_t^{xy}; \mathcal{C}_{\mathrm{pose}}^{\mathrm{snap}}) \setminus \{c_{\mathrm{cur}}\}$ ($\pi_c = \mathrm{Plan}(p_t^{xy}, c), \nu(\pi_c) > \nu_t$), ranked by Main Paper (10).\par
\noindent\hspace{0.85em}[10] \emph{Commit repair (for frame $f_t{+}1$ and query $t{+}1$):} If $\mathrm{opt} \neq \bot$: for $\RP$, if $\mathcal{C}_{\mathrm{pose}}^{\mathrm{tmp}} \neq \bot$ matches $\nu(\pi')$, adopt $\mathcal{C}_{\mathrm{pose}}^{\mathrm{snap}} \leftarrow \mathcal{C}_{\mathrm{pose}}^{\mathrm{tmp}}, c_{\mathrm{cur}} \leftarrow c_{\mathrm{cur}}', \bar{\mu}_{\mathrm{latched}} \leftarrow \bar{\mu}_{\mathrm{def}}, \hat{\mu}_{\mathrm{def}} \leftarrow \bot$ and clear all 60 lattice \texttt{blocked} flags in $\mathcal{H}_t$ while keeping $(n_F, n_{\mathrm{pose}}, \tau_{\mathrm{cool}}^{\mathrm{until}}, n_{\mathrm{tot}}, n_{\mathrm{sw}}, \tau_{\mathrm{sw}}^{\mathrm{last}})$, then set $\pi_t \leftarrow \pi', j_t \leftarrow 0, \nu_t \leftarrow \nu(\pi'), n_{\mathrm{pose}}(c_{\mathrm{cur}}) \mathrel{+}= 1$; for $\SW$ (dropping any uncommitted $\mathcal{C}_{\mathrm{pose}}^{\mathrm{tmp}}$), cool down prior key until $\tau_t + \tau_{\mathrm{cool}}$, set $c_{\mathrm{cur}} \leftarrow c^\star, (A_{\mathrm{latched}}, \Sigma_{\mathrm{latched}}, \bar{\mu}_{\mathrm{latched}}) \leftarrow (A(c^\star), \Sigma(c^\star), \bar{\mu}(c^\star)), \hat{\mu}_{\mathrm{def}} \leftarrow \bot, \pi_t \leftarrow \pi_{c^\star}, j_t \leftarrow 0, \nu_t \leftarrow \nu(\pi_{c^\star}), n_{\mathrm{sw}} \mathrel{+}= 1, \tau_{\mathrm{sw}}^{\mathrm{last}} \leftarrow \tau_t$; in both cases $n_{\mathrm{tot}} \mathrel{+}= 1$, clear $(\mathcal{W}_t, \tau_{\mathrm{ex}})$ (Line~[03a] re-gates $c_{\mathrm{cur}}$ before query $t{+}1$'s [03b] can apply PMG control).\par
\noindent\hspace{0.85em}[11] \emph{Exhausted or infeasible fallback:} Else ($n_{\mathrm{tot}} \geq B$ or $\mathrm{opt} = \bot$), cool down $c_{\mathrm{cur}}$ and set $f_{\mathrm{fb}} \leftarrow 1$ (publishing \texttt{NO\_PMG\_STUB} for all $f' \in (f_t, F_{\max}]$ so query $t{+}1$'s [03b], if $f_{t+1} \leq F_{\max}$, overwrites $a_{\mathrm{hold}} \leftarrow a_{\mathrm{cache}}^{\mathrm{VLA}}$ permanently).\par
\noindent Erase $(\PMG_t, \mathcal{M}_t, \mathcal{H}_t, \mathcal{W}_t)$ at mission end and export coordinate-free method counters.\par
\end{quote}

\subsection{Offline rule evolution}
Algorithm~2 specifies one generation of our sequential best-so-far cascade implementing Main Paper (2) ($17 + 12 + 12m = 65$ attempted rollouts when all $m{=}3$ proposals reach Level~4, as held for all $9/9$ study proposals). Strict firewalling separates: (i) proposer $\Phi$, receiving whitelisted scalar summary $\mathcal{D}_k$ (arrival rate, mean NE, timeouts, valid stalls, replan/switch/fallback counts, stalls with/without recovered progress, PMG override queries, dominant stall pattern, and neutralized route tags, with zero coordinates, keys, timestamps, or IDs); (ii) Level~2 synthetic contracts verifying \emph{decoy} rejection (wrong-anchor, wrong-signature, hard-invalid poses), 17-key \texttt{TICVLA\_PMG\_*} \emph{payload} schema (zero ground-truth leak), fallback-\emph{lease} non-reentry, and cross-mission \emph{reset}; (iii) Level~3 low-cost trace oscillation pre-screen over verifier-private traces $\mathcal{T}_k$: each trace $\tau \in \mathcal{T}_k$ stores per-query samples, candidate views $\mathcal{C}_t$, and last-recorded route map $\mathcal{R}_\tau = \{\kappa(r): r\}$ keyed solely by candidate key $\kappa$; the lookup planner returns $\mathcal{R}_\tau[\kappa]$ stamped with \texttt{planned\_from} $= p_t$ and $\nu_{\mathrm{next}} \mathrel{+}= 1$ (checking \texttt{route\_usable} solely on stored booleans and finite waypoints without re-running endpoint/connector obstacle checks after centroid shifts), or an unreachable route if $\kappa \notin \mathcal{R}_\tau$; post-divergence replay resolves $c_{\mathrm{cur}} \leftarrow \mathcal{C}_t[\kappa_{\mathrm{rep}}]$ (or last seen view), clamps $j_t = \min(j_t^{\mathrm{rec}}, |\pi_{\mathrm{rep}}|{-}1)$, and inherits recorded \texttt{pmg\_control\_applied} flags (false right after replayed $\FB$), where an unrecovered stall chain is a contiguous run of $\RP/\SW$ events each ending in another stall (resetting whenever a later full window gains $\Delta d_{t,W} \geq \epsilon$, waypoint index advances, or $\FB$ fires; under $B{=}4$, stall decisions $\leq 5$, so $>8/\mathrm{min}$ is inactive and $A{\to}B{\to}A$ ping-pong is the active pre-screen filter). (iv) Level~4 runs closed-loop 3D physics on disjoint $\mathcal{U}_{\mathrm{sel}}$: with $\mathrm{Imp}(C, I) \iff (\mathrm{SR}(C) - \mathrm{SR}(I) > 10^{-9}) \lor (|\mathrm{SR}(C) - \mathrm{SR}(I)| \leq 10^{-9} \land \mathrm{NE}(I) - \mathrm{NE}(C) > 10^{-9} \land \mathrm{SPL}_{\mathrm{Euclid}}(C) - \mathrm{SPL}_{\mathrm{Euclid}}(I) > 10^{-9})$, $r^{(j)}$ promotes iff $\mathrm{Imp}(r^{(j)}, r_{\mathrm{best}})$ holds macro-wide on common-finished $\mathcal{P}_{\mathrm{pair}}$ and on $\geq 2$ routes in $\mathcal{U}_+$ with zero rise in collision rate/count (overall and per route) or invalid executions/ticks on $\mathcal{P}_{\mathrm{pair}}$ (paired gain need not imply planned-12 monotonicity, though all promoted rules improved both; splitting route checks into active non-saturated strict gain, ceiling-saturated non-inferiority, and zero-override route stability prevents pass-by r19 from satisfying a mechanistic gain gate).

\begin{quote}\footnotesize
\noindent\textbf{Algorithm 2: Verification-Guided Rule Calibration}\par
\noindent\emph{Input:} Round-start incumbent $r_k$, diagnostic routes $\mathcal{U}_{\mathrm{diag}}$ ($17$ scenarios), selection routes $\mathcal{U}_{\mathrm{sel}}$ ($12$ scenarios), proposal count $m$.\par
\noindent [01] Run $r_k$ on $\mathcal{U}_{\mathrm{diag}}$ ($17$ rollouts) to export whitelisted summary $\mathcal{D}_k$ and verifier-private traces $\mathcal{T}_k$; run $r_k$ on $\mathcal{U}_{\mathrm{sel}}$ ($12$ rollouts) to record baseline outcomes $\mathcal{O}_k$.\par
\noindent [02] Synthesize patches $(\Delta_k^{(1)}, \dots, \Delta_k^{(m)}) \leftarrow \Phi(r_k, \mathcal{D}_k; \zeta_k)$ and set $(r_{\mathrm{best}}, \mathcal{O}_{\mathrm{best}}) \leftarrow (r_k, \mathcal{O}_k)$.\par
\noindent [03] For $j = 1, \dots, m$:\par
\noindent\hspace{0.5em}[04] Compile $r^{(j)} \leftarrow \mathrm{Compile}(r_k, \Delta_k^{(j)})$; if $r^{(j)} = \bot$, record compile rejection and continue.\par
\noindent\hspace{0.5em}[05] Level 1 (\emph{rule validity}): Reject if $r^{(j)}$ violates schema domains, immutable locks ($B{=}4, \tau_{\mathrm{sw}}{=}4.0\,\mathrm{s}$, clearance, reachability), coordinate-free syntax, or equals $r_{\mathrm{best}}$.\par
\noindent\hspace{0.5em}[06] Level 2 (\emph{synthetic safety}): Reject if $r^{(j)}$ fails any deterministic decoy, 17-key payload, fallback-lease, or mission-reset contract.\par
\noindent\hspace{0.5em}[07] Level 3 (\emph{trace oscillation pre-screen}): Replay $r^{(j)}$ on $\mathcal{T}_k$ under the borrowed-route lookup contract; reject on switch-cap overflow, $>8$ stall decisions/$60\,\mathrm{s}$, or $A \to B \to A$ key return within an unrecovered stall chain.\par
\noindent\hspace{0.5em}[08] Level 4 (\emph{closed-loop selection}): Run $r^{(j)}$ on $\mathcal{U}_{\mathrm{sel}}$ ($12$ rollouts) to obtain $\mathcal{O}^{(j)}$ and common-finished $\mathcal{P}_{\mathrm{pair}}$ with $\mathcal{O}_{\mathrm{best}}$. Reject if $|\mathcal{P}_{\mathrm{pair}}| < 6$, $|\mathcal{U}_+| < 3$, $r^{(j)}$ crashes on any $\mathcal{O}_{\mathrm{best}}$-finished scenario, raises collision rate/count (overall or in any route) or invalid-candidate executions/control ticks on $\mathcal{P}_{\mathrm{pair}}$, fails macro $\mathrm{Imp}(r^{(j)}, r_{\mathrm{best}})$ on $\mathcal{P}_{\mathrm{pair}}$, or satisfies $\mathrm{Imp}(r^{(j)}_u, r_{\mathrm{best},u})$ on $< 2$ routes $u \in \mathcal{U}_+$. Else promote $(r_{\mathrm{best}}, \mathcal{O}_{\mathrm{best}}) \leftarrow (r^{(j)}, \mathcal{O}^{(j)})$ and log rule SHA-256 digest.\par
\noindent [09] Return $r_{k+1} \leftarrow r_{\mathrm{best}}$.\par
\end{quote}

\section{Declarative rule parameterization}
\label{app:rulespace}

\begin{table*}[!t]
\centering
\caption{Complete 11-parameter vectors for all 12 rules (6 named + 6 rejected proposals; 12-hex rule SHA-256 prefixes under immutable locks: hard spatial-relation validity, $\geq 0.75\,\mathrm{m}$ standoff, $0.45\,\mathrm{m}$-inflated pose clearance and $0.5\,\mathrm{m}$ A* reachability, absorbing fallback, turn exemption capped at $W$, $\tau_{\mathrm{sw}}{=}4.0\,\mathrm{s}$, $B{=}4$), followed by the cross-table configuration matrix (\texttt{wrap:} 8-hex wrapper SHA-256 prefix).}
\label{tab:app-rules-and-configs}
\footnotesize
\setlength{\tabcolsep}{2.7pt}
\begin{tabular}{@{}llccccccccccc@{}}
\toprule
\textbf{Rule / Proposal} & \textbf{Version (12-Hex SHA)} & \textbf{$W$ (s)} & \textbf{$\epsilon$ (m)} & \textbf{Order} & \textbf{$N_{\mathrm{rep}}$} & \textbf{Sw.\ Flag} & \textbf{$\tau_{\mathrm{cool}}$ (s)} & \textbf{$B_S$} & \textbf{$\alpha$} & \textbf{$\beta$} & \textbf{$\gamma$} & \textbf{$\delta$} \\
\midrule
Seed $r_0$ & v901 (\textsc{0c5800f157cb}) & 3.500 & 0.300 & $[\SW,\RP]$ & 0 & True & 25.0 & 1 & 2.00 & 0.10 & 0.400 & 1.000 \\
Rand G1 $j{=}1$ (rej.) & cand (\textsc{83c2bcb6d6ba}) & 3.518 & 0.300 & $[\SW,\RP]$ & 0 & True & 25.0 & 1 & 2.00 & 0.10 & 0.111 & 1.000 \\
Rand G1 $j{=}2$ ($r_{\mathrm{rand}}$) & v902r (\textsc{3c615b4ff024}) & 3.500 & 0.300 & $[\SW,\RP]$ & 0 & True & 25.0 & 1 & 2.00 & 0.20 & 0.400 & 1.816 \\
Rand G1 $j{=}3$ (rej.) & cand (\textsc{12b69dc9d2cf}) & 3.500 & 0.388 & $[\SW,\RP]$ & 1 & True & 25.0 & 1 & 2.00 & 0.10 & 0.400 & 1.000 \\
\midrule
LLM G1 $j{=}1$ ($r_1$) & v902 (\textsc{a329c074c9ab}) & 4.000 & 0.250 & $[\RP,\SW]$ & 2 & True & 15.0 & 2 & 2.00 & 0.10 & 0.400 & 1.500 \\
LLM G1 $j{=}2$ (rej.) & cand (\textsc{eb978dd23c59}) & 4.500 & 0.400 & $[\RP,\SW]$ & 1 & True & 15.0 & 2 & 1.50 & 0.10 & 0.400 & 2.500 \\
LLM G1 $j{=}3$ (rej.) & cand (\textsc{d14275a44e17}) & 3.500 & 0.300 & $[\RP,\SW]$ & 1 & True & 25.0 & 2 & 2.00 & 0.10 & 0.400 & 2.000 \\
\textbf{LLM G2 $j{=}1$ ($r_2$, Frozen)} & \textbf{v903 (\textsc{f7405a82ae41})} & \textbf{4.000} & \textbf{0.250} & \textbf{$[\RP,\SW]$} & \textbf{1} & \textbf{True} & \textbf{10.0} & \textbf{3} & \textbf{2.00} & \textbf{0.10} & \textbf{0.600} & \textbf{3.000} \\
LLM G2 $j{=}2$ (rej.) & cand (\textsc{6dc5428c366d}) & 4.500 & 0.300 & $[\RP,\SW]$ & 1 & True & 10.0 & 3 & 2.50 & 0.20 & 0.400 & 2.500 \\
LLM G2 $j{=}3$ (rej.) & cand (\textsc{26333ddf116e}) & 4.000 & 0.250 & $[\RP,\SW]$ & 1 & True & 10.0 & 3 & 2.50 & 0.10 & 0.400 & 3.000 \\
\midrule
Calibrated $r_{\mathrm{cal}}$ & v904 (\textsc{af666071cf9a}) & 2.000 & 0.120 & $[\RP,\SW]$ & 1 & True & 12.0 & 2 & 1.00 & 0.60 & 0.250 & 2.000 \\
Lateral $r_{\mathrm{lat}}$ & v910 (\textsc{c46881822c51}) & 1.800 & 0.150 & $[\SW,\RP]$ & 0 & True & 15.0 & 3 & 2.50 & 0.05 & 0.450 & 3.500 \\
\bottomrule
\end{tabular}

\vspace{3pt}
\setlength{\tabcolsep}{1.50pt}
\begin{tabular}{@{}llccccl@{}}
\toprule
\textbf{Experiment / Table} & \textbf{Split \& Scenarios} & \textbf{Active Rule} & \textbf{$\sigma_{\mathrm{corr}}$} & \textbf{Spatial / Turn Gate} & \textbf{Box Block} & \textbf{Role \& Chronological Freeze Note} \\
\midrule
Main Table~1, 4B--C & Primary R1--R7 ($N{=}58$) & $r_{\mathrm{cal}}$ (v904) & $0$ & Spatial on, Turn off & Off & Primary dev comparison (\texttt{wrap:2d95e049}) \\
Main Table~4A & R1, R2, R5 ($n{=}24$) & None, $r_{\mathrm{lat}}$, $r_{\mathrm{cal}}$ & $0$ & Spatial on, Turn off & 20/24 on & Fixed-frontend recovery rule isolation \\
Main Table~5 & Corridor R3, R7 ($n{=}20$) & $r_{\mathrm{cal}}$ (v904) & $0$ vs.\ $1$ & Spatial on, Turn off & Off & \texttt{2d95e049}; PCA/Manh.\ share \texttt{9bbd2d48} \\
Main Table~2, S3 & $\mathcal{U}_{\mathrm{diag}}$ (17) $\to$ $\mathcal{U}_{\mathrm{sel}}$ (12) & $r_0 \to r_1 \to r_2$ & $0$ & Spatial on, Turn on & On & Within-split calibration (\texttt{wrap:24164b9d}) \\
Table~S4 (Val.) & Dev Validation ($n{=}17$, 4 rts) & $r_2$ (v903) & $0$ & Spatial on, Turn on & Off & \texttt{wrap:24164b9d} (2026-12-13, 0 edits) \\
\textbf{Main Table~3, S4 (Test)} & \textbf{Held-Out Test ($N{=}39$, 9 rts)} & \textbf{$r_2$ (v903)} & \textbf{$0$} & \textbf{Spatial on, Turn on} & \textbf{Off} & \textbf{One-shot \texttt{wrap:24164b9d} lock (19:02Z)} \\
\bottomrule
\end{tabular}
\end{table*}

Table~\ref{tab:app-rules-and-configs} (top) lists all 11 parameters ($W \in [1.0,5.0]\,\mathrm{s}$, $\epsilon \in [0.05,0.50]\,\mathrm{m}$, order over $\{\RP,\SW\}$, $N_{\mathrm{rep}} \in \{0,1,2\}$, switch flag $\in \{\text{False},\text{True}\}$, $\tau_{\mathrm{cool}} \in [2.0,60.0]\,\mathrm{s}$, $B_S \in \{0,1,2,3\}$, $\alpha,\beta,\gamma \in [0,3]$, $\delta \in [0,5]$; each proposal compiles onto round-start $r_k$). Constraint programs evaluate $\mathcal{K} = \mathcal{K}_{\mathrm{spatial}} \cup \mathcal{K}_{\mathrm{geom}}$ on planar base-height $c=(c_x,c_y,z_0)$ and anchors $a=(a_x,a_y,z_0)$ ($d = \|c - a\|_2, \Delta x = c_x - a_x, \Delta y = c_y - a_y, \sigma(z) = (1 + e^{-z})^{-1}$). Each predicate in $\mathcal{K}_{\mathrm{spatial}}$ carries a hard-enforcement boolean (if marked hard, failure invalidates $c$) and a $[0,1]$ soft score: \texttt{between}$(a,b)$ gives $\exp(-\|c - \frac{a+b}{2}\|_2 / \max(0.5, 0.35\|a-b\|_2))$ (satisfied at $\geq 0.5$); \texttt{distance}$(a,v,\text{tol})$ gives $\exp(-|d-v|/\max(\text{tol},10^{-6}))$ ($\text{tol}=\max(0.2, 0.15v)$, satisfied if $|d-v|\leq\text{tol}$); \texttt{near}/\allowbreak\texttt{far} give $\sigma(\pm(\theta_d - d))$ ($\theta_d = v$ if given else $2.0 / 4.0\,\mathrm{m}$, satisfied if $d \leq \theta_d$ / $d \geq \theta_d$); \texttt{left}/\allowbreak\texttt{right}/\allowbreak\texttt{front}/\allowbreak\texttt{behind} give $\sigma(2m_{\mathrm{dir}})$ for $m_{\mathrm{dir}} \in \{-\Delta x, +\Delta x, +\Delta y, -\Delta y\}$ (satisfied if $m_{\mathrm{dir}} > 0$); \texttt{facing}$(a)$ evaluates stamped yaw $\theta_{b,j}$ via $\Delta\theta = |\mathrm{wrap}(\theta_{b,j} - \mathrm{atan2}(a_y - c_y, a_x - c_x))|$, giving $\exp(-\Delta\theta)$ (satisfied if $\Delta\theta \leq 30^\circ$). Geometric guards $\mathcal{K}_{\mathrm{geom}}$ enforce hard \texttt{reachable} ($\ind[c^{xy}\text{ free on }0.45\,\mathrm{m}\text{-inflated }\mathcal{M}_t]$) and, iff $x$ contains a non-blocking clause, hard \texttt{non\_blocking} ($\ind[(p_{\mathrm{obs}}^{xy}, c^{xy})\text{ unblocked on }0.45\,\mathrm{m}\text{-inflated }\mathcal{M}_t]$, cached at each $4\,\mathrm{Hz}$ refresh and committed deferred $\RP$ rebuild). Soft score $s_C(c) = 0$ if any hard predicate fails, else the mean across all predicates in $\mathcal{K}_{\mathrm{prog}}$ (including \texttt{reachable}${=}1$): on the faithful anchor path ($\mathcal{K}_{\mathrm{act}}(a){=}\{\texttt{near}(a,2.0\,\mathrm{m}), \texttt{reachable}(\text{hard})\}$; general \texttt{ConstraintCompiler} relations require \texttt{instruction\_program}), hard-valid poses give $s_C(c){=}\frac{1}{2}(\sigma(2.0{-}d)+1)\in[0.634,0.866]$ ($0.8655{\geq}0.80$ at $\rho_1{=}1.0\,\mathrm{m}$). Signature $\Sigma$ is the SHA-256 hex digest of canonical sorted JSON over target and constraint tuples. Proposer settings: \texttt{deepseek-chat} ($T{=}0.7, m{=}3$) vs.\ two-field local perturbation (\texttt{seed=901/0}). Rule $r_{\mathrm{cal}}$ came from a two-point $6\,\mathrm{m}$ check on $\mathcal{U}_{\mathrm{diag}}$ evaluated under candidate tag \texttt{v903} (\textsc{cd659a958a8e} at $\epsilon{=}0.12\,\mathrm{m}$ gave $16.95\,\mathrm{m}$ NE vs.\ $18.52\,\mathrm{m}$ for \textsc{6d2a6491ed8b} at $\epsilon{=}0.18\,\mathrm{m}$ under tied $7/17$ [$35.0\%$ $\mathrm{SR}_{\mathrm{route}}$], freezing $\epsilon{=}0.12\,\mathrm{m}$ as \texttt{v904} \textsc{af666071cf9a}; candidate runs share nominal version strings while 12/8-hex \texttt{rule:}/\texttt{wrap:} prefixes of full 64-hex SHA-256 canonical-JSON digests identify configs, including controls \textsc{7d2631c14729} and \textsc{9895427c4c96} with \texttt{extra\_grounding\_override}), whereas $r_{\mathrm{lat}}$ is an uncalibrated lateral baseline. Under \texttt{faithful=True}, two legacy rule-preimage fields are inactive (\texttt{FAITHFUL\_}\allowbreak\texttt{INACTIVE\_}\allowbreak\texttt{FIELDS}): \texttt{fallback\_}\allowbreak\texttt{reentry\_s}${=}30\,\mathrm{s}$ (\texttt{absorbing\_}\allowbreak\texttt{fallback=}\allowbreak\texttt{True}) and \texttt{max\_}\allowbreak\texttt{alternatives\_}\allowbreak\texttt{planned}${=}4$ (latching and $\SW$ probe all hard-valid poses). In Table~5, $\sigma_{\mathrm{corr}}{=}0$ uses \texttt{2d95e049} while PCA and Manhattan share \texttt{9bbd2d48} (\texttt{demo\_}\allowbreak\texttt{route\_}\allowbreak\texttt{guide}, $15\,\mathrm{m}$ \texttt{end\_}\allowbreak\texttt{gate\_}\allowbreak\texttt{progress}, $1.0\times$ leg speed, \texttt{ordinal\_}\allowbreak\texttt{aisle}), isolating wall snapping ($2/10{\to}10/10$ R3); Table~4C disables Door (\texttt{0fb1b748}), Pass-By (\texttt{b50ef9ce}), and Plural (\texttt{36e7836d}) groups.

\section{Benchmark scenario mapping}
\label{app:per-route}

\begin{table*}[!t]
\centering
\caption{Disaggregated per-route arrival counts across the seven primary route families for Main Table~1, Table~4B--C, and single-pass $N{=}29$ runs (R1--R7, top; note the two $N{=}29$ repeat-1 rows change both $\sigma_{\mathrm{corr}}$ and rule [$r_{\mathrm{cal}}$ vs.\ $r_{\mathrm{lat}}$], whereas Main Table~5 isolates $\sigma_{\mathrm{corr}} \in \{0,1\}$ under fixed $r_{\mathrm{cal}}$) and the nine unseen held-out test routes (bottom, Valid Completed and All-39 Planned protocols).}
\label{tab:app-routes}
\footnotesize
\setlength{\tabcolsep}{1.55pt}
\begin{tabular}{@{}lccccccccccc@{}}
\toprule
\textbf{Primary Suite ($N{=}58$ or $29$)} & \textbf{R1 Hosp.} & \textbf{R2 Elev.} & \textbf{R3 Hall.} & \textbf{R4 Court.} & \textbf{R5 Pillar} & \textbf{R6 Cone} & \textbf{R7 Rack} & \textbf{$\mathcal{U}_{\mathrm{diag}}$ (\%)} & \textbf{$\mathcal{U}_{\mathrm{sel}}$ (\%)} & \textbf{Trial (\%)} & \textbf{Route (\%)} \\
\midrule
Detector + PMG (6\,m, $N{=}58$) & 10/10 & 1/10 & 0/10 & 4/4 & 0/4 & 1/10 & 1/10 & 27.5 & 40.0 & 29.3 & 32.9 \\
TIC-VLA (Frozen SOTA, $N{=}58$) & 9/10 & 2/10 & 2/10 & 4/4 & 3/4 & 0/10 & 1/10 & 51.3 & 36.7 & 36.2 & 45.0 \\
\textbf{EvoPMG-Nav ($\sigma_{\mathrm{corr}}{=}0, r_{\mathrm{cal}}, N{=}58$)} & \textbf{10/10} & \textbf{10/10} & 1/10 & \textbf{4/4} & \textbf{4/4} & \textbf{10/10} & \textbf{6/10} & 77.5 & \textbf{86.7} & 77.6 & 81.4 \\
\midrule
4B: Frame-Pruned (\texttt{recent}, $58\mathrm{v}$) & 10/10 & 10/10 & 0/10 & 4/4 & 3/4 & 10/10 & 3/10 & 68.8 & 76.7 & 69.0 & 72.1 \\
4C: w/o Door Geometry Filter ($57\mathrm{v}$) & 10/10 & 2/10 & 1/10 & 4/4 & 4/4 & 9/10 & 6/10 & 57.5 & 83.3 & 62.1 & 68.6 \\
4C: w/o Sequential Pass-By Gate ($57\mathrm{v}$) & 10/10 & 10/10 & 1/10 & 4/4 & 0/4 & 10/10 & 6/10 & 52.5 & 86.7 & 70.7 & 67.1 \\
4C: w/o Plural Clustering ($56\mathrm{v}$) & 10/10 & 10/10 & 1/10 & 4/4 & 4/4 & 6/10 & 6/10 & 77.5 & 73.3 & 70.7 & 75.7 \\
4C: w/o Synonym Expansion ($57\mathrm{v}$) & 10/10 & 7/10 & 1/10 & 4/4 & 4/4 & 10/10 & 6/10 & 70.0 & 86.7 & 72.4 & 77.1 \\
\midrule
No-Recovery Base ($N{=}29$ rep.1, $28\mathrm{v}$) & 5/5 & 5/5 & 0/5 & 2/2 & 2/2 & 3/5 & 2/5 & 75.0 & 66.7 & 65.5 & 71.4 \\
\midrule
EvoPMG-Nav ($\sigma_{\mathrm{corr}}{=}0, r_{\mathrm{cal}}, N{=}29$ rep.1) & 5/5 & 5/5 & 1/5 & 2/2 & 2/2 & 5/5 & 4/5 & 80.0 & 93.3 & 82.8 & 85.7 \\
EvoPMG-Nav ($\sigma_{\mathrm{corr}}{=}1, r_{\mathrm{lat}}, N{=}29$ rep.1) & 4/5 & 5/5 & 5/5 & 2/2 & 2/2 & 5/5 & 1/5 & 95.0 & 73.3 & 82.8 & 85.7 \\
\bottomrule
\end{tabular}

\vspace{3pt}
\setlength{\tabcolsep}{2.8pt}
\begin{tabular}{@{}lcccccccccccc@{}}
\toprule
\textbf{Held-Out Test ($N{=}39$ One-Shot)} & \textbf{r02} & \textbf{r03} & \textbf{r05} & \textbf{r08} & \textbf{r10} & \textbf{r14} & \textbf{r15} & \textbf{r18} & \textbf{r20} & \textbf{Total Solved} & \textbf{Trial (\%)} & \textbf{9-Route (\%)} \\
\midrule
TIC-VLA (Valid Completed) & 2/5 & 5/5 & 2/5 & 5/5 & 0/5 & 0/2 & 0/1 & 3/5 & 2/4 & 19/37 & 51.4 & 43.3 \\
\textbf{EvoPMG-Nav ($r_2$, Valid Completed)} & \textbf{5/5} & \textbf{5/5} & \textbf{4/5} & \textbf{5/5} & 0/4 & 0/2 & \textbf{2/2} & \textbf{4/5} & \textbf{2/5} & \textbf{27/38} & \textbf{71.1} & \textbf{66.7} \\
\midrule
TIC-VLA (All-39 Planned) & 2/5 & 5/5 & 2/5 & 5/5 & 0/5 & 0/2 & 0/2 & 3/5 & 2/5 & 19/39 & 48.7 & 42.2 \\
\textbf{EvoPMG-Nav ($r_2$, All-39 Planned)} & \textbf{5/5} & \textbf{5/5} & \textbf{4/5} & \textbf{5/5} & 0/5 & 0/2 & \textbf{2/2} & \textbf{4/5} & \textbf{2/5} & \textbf{27/39} & \textbf{69.2} & \textbf{66.7} \\
\bottomrule
\end{tabular}
\end{table*}

Table~\ref{tab:app-routes} disaggregates per-route arrival across the 85-scenario (20-route) DynaNav release (benchmark SHA-256 \textsc{62d8abec03dc}; route partition seed $20261016$, split SHA-256 \textsc{11ea46eaebcb}) across the four 3D USD buildings (Hospital 01--25, Office 26--50, Outdoor 51--60, Warehouse 61--85) with per-mission $(\PMG_t, \mathcal{M}_t, \mathcal{H}_t)$ erasure and identical frozen TIC-VLA weights. Primary routes: R1 (r01, 01--05, $\mathcal{U}_{\mathrm{diag}}$), R2 (r06, 26--30, $\mathcal{U}_{\mathrm{diag}}$, $16.1\,\mathrm{m}$ depth), R3 (r07, 31--35, $\mathcal{U}_{\mathrm{diag}}$), R4 (r11, 51--52, $\mathcal{U}_{\mathrm{sel}}$, $4.0\,\mathrm{m}$), R5 (r12, 53--54, $\mathcal{U}_{\mathrm{diag}}$, $4.0\,\mathrm{m}$), R6 (r16, 61--65, $\mathcal{U}_{\mathrm{sel}}$, $14.5\,\mathrm{m}$ depth), and R7 (r19, 76--80, $\mathcal{U}_{\mathrm{sel}}$; $1.5\,\mathrm{m}$ indoor/whse). In Main Table~1 ($N{=}58$), TIC-VLA ($57\mathrm{v}$, pass-1 Scen.~76 crash) and EvoPMG-Nav ($57\mathrm{v}$, pass-2 Scen.~78 crash) have one R7 crash each ($58\mathrm{v}$ others); Table~4C substitutes two-pass R2+R5+R6 onto the primary routes (one R6 Scen.~64 crash in w/o-Plural [$56\mathrm{v}$]); Main Table~5 slices R3+R7 directly from those primary runs for TIC-VLA ($19\mathrm{v}$) and $\sigma_{\mathrm{corr}}{=}0$ ($19\mathrm{v}$) alongside two-pass R3+R7 runs for PCA ($19\mathrm{v}$, pass-2 Scen.~77 crash) and $\sigma_{\mathrm{corr}}{=}1$ ($19\mathrm{v}$, pass-1 Scen.~80 crash). Validation spans r04 (16--20), r09 (41--45), r13 (55: $1.0\,\mathrm{m}$, 56: $4.0\,\mathrm{m}$), and r17 (66--70); test spans r02 (06--10), r03 (11--15), r05 (21--25), r08 (36--40), r10 (46--50), r14 (57: $1.0\,\mathrm{m}$, 58: $2.0\,\mathrm{m}$), r15 (59--60, $4.0\,\mathrm{m}$), r18 (71--75), and r20 (81--85) ($1.5\,\mathrm{m}$ indoor/warehouse) (TIC-VLA crashes: Scens.~60, 82 [$37\mathrm{v}$]; Ours: Scen.~46 [$38\mathrm{v}$]). Pre-registered overlay \textsc{a29cd3c50a43} aligns R6 62--65 text to unmodified 61 for all methods (raw 61: $0/2$ TIC-VLA vs.\ $2/2$ Ours; excluding R6 yields $52.5\%{\to}78.3\%$, and excluding R2+R6 yields $59.0\%{\to}74.0\%$). Because the 20-route split is route-disjoint across four shared buildings and DINO uses only instruction phrases, \texttt{legacy\_synonyms} (10 alias groups plus \emph{elevator door} curated after stripping USD prims) is invariant on $80/85$ scenarios ($17/17$ Val, $39/39$ Test), affecting only R2 ($7/10$ solved, $4.56\,\mathrm{m}$ NE at \texttt{False}).

\section{Extended experimental telemetry}
\label{app:telemetry}

\subsection{Proposal verification ledger}
Table~\ref{tab:app-rsi-ledger} reports the 15-row Level-4 ledger backing Main Table~2 (\texttt{Plan 12} vs.\ \texttt{Pair k} intersections, valid NE, scope-matched $\mathrm{SPL}_{\mathrm{Euclid}}$, crashed IDs, incumbent-at-intersection Route SR \emph{Inc.Rt}, and repairs \emph{Rep.}), logging \emph{$0$ live invalid executions and $0$ invalid control ticks across every paired $\mathcal{P}_{\mathrm{pair}}$ and all-12 row} (in DynaNav Isaac Sim, contact-sensor \texttt{collision\_telemetry} is unavailable so logged \texttt{collisions}$=0$ ties vacuously, while incumbent-finished crash protection and live invalid-pose checks remain active). On $\mathcal{U}_{\mathrm{sel}}$ (R4 51--52, R6 61--65, R7 76--80; $65$ rollouts = $16.56$ worker-hours Random; $130$ rollouts = $27.77$ worker-hours, $15.2$ GPU wall hours, $6$ API calls DeepSeek-V3), Random $r_0$ ($10\mathrm{v}$, crashes 76,77) solves $\{51, 62\}$ ($23.3\%$), and LLM $r_0$ ($9\mathrm{v}$, crashes 76--78) solves $\{52, 79\}$ ($23.3\%$ all-12; $33.3\%$ Pair 9 $\{1/2, 0/5, 1/2\}$). Solved IDs and per-route $\mathrm{Imp}$ gates: Random $j{=}1$ $\{51\}$ ($1/9$, crash 79); Random $j{=}2$ $\{51,52,62\}$ ($23.3\%{\to}40.0\%$ Pair 10: \emph{r11} SR $1/2{\to}2/2$ [NE $14.81{\to}3.99\,\mathrm{m}$, SPL $0.500{\to}1.000$] and \emph{r16} SR tie $1/5{\to}1/5$ broken by NE $18.50{\to}3.77\,\mathrm{m}$, SPL $0.165{\to}0.174$); Random $j{=}3$ $\{52,76,77,79,80\}$ ($5/11$, rejected on crash 61); LLM G1 $j{=}1$ ($r_1$) $\{51,52,63,64,77,80\}$ ($6/12 \Rightarrow 60.0\%$; Pair 9 $5/9$ $\{51,52,63,64,80\} \Rightarrow 63.3\%$, \emph{r11} $1/2{\to}2/2$, \emph{r16} $0/5{\to}2/5$); LLM G1 $j{=}2$ $\{52,62,63,64,65,77,79\}$ ($56.7\% < 60.0\%$, rej.); LLM G1 $j{=}3$ $\{51,52,65\}$ (crash 76). At Gen-2 start, $r_1$ on perturbed $\mathcal{U}_{\mathrm{diag}}$ ($17\mathrm{v}$; Round-1 $\mathcal{D}_0$ prompted $r_1$) lifts arrival $3/17$ ($\{26,53,54\}$ LLM $r_0$, $30.0\%$ Route, $21.06\,\mathrm{m}$ NE, $0.176$ SPL; $\{05,53,54\}$ Rand $r_0$) to $5/17$ ($\{02,03,04,34,53\}$, $32.5\%$ Route, $18.20\,\mathrm{m}$ NE, $0.256$ SPL, R1 $0/5{\to}3/5$, stall recovery $1/22{\to}10/40$); fresh $\mathcal{U}_{\mathrm{sel}}$ rerun solves $\{51,52,62,64,79,80\}$ ($60.0\%$), promoting $r_2$ ($\{51,52,62,63,64,65,76,77,80\} \Rightarrow 80.0\%$, \emph{r16} $2/5{\to}4/5$, \emph{r19} $2/5{\to}3/5$) and rejecting G2 $j{=}2$ ($\{63,77\}$, crash 76) and $j{=}3$ ($\{63,65,78,79\}$, crashes 76,80). Override logs show $82/83$ valid main-search trials on r11+r16 run active PMG control ($78/83$ commit repairs; only LLM $r_0$ Scen.~65 logged $0$ overrides, lifting $25.0\%{\to}\allowbreak 70.0\%{\to}\allowbreak 90.0\%$ active macro SR, $1/7{\to}\allowbreak 4/7{\to}\allowbreak 6/7$; Gen-2 keeps r11 at $2/2$ [repairs $8{\to}5$] and lifts r16 $2/5{\to}4/5$ [repairs $16{\to}13$, total $24{\to}18$]), whereas pass-by r19 (60\,s end-gate deferral) logs $0$ \texttt{pmg\_override\_ticks} across all $50$ valid search runs, so under strict active-route \texttt{require\_active\_route\_imp=True} (\texttt{judge.py}), $r_1$ and $r_{\mathrm{rand}}$ ($2/2$ active) promote while $r_2$ ($1/2$ active at ceiling r11 $2/2$, SPL $1.000{\to}0.783$) is rejected ($15/17$ vs.\ $14/17$ archived). Across four 53-rollout controls ($212$ CSV rows) from $r_{\mathrm{cal}}$ (\textsc{af666071cf9a}), two pure 11-D unperturbed-select sessions ($4/4$ rejected) and two extended perturbed-select sessions ($4/4$ rejected) failed Level~4 under both archived and active-route gates ($8/8$ rejected: macro ties/drops, candidate crashes on Scens.~61/78, or single-route r19 gain). Pre-simulation screening on $86$ synthetic/random rules ($12$ L1-invalid, $12$ stress, $2$ tracked, $60$ random) rejects $12/12$ at L1 ($0.22\,\mathrm{ms}$), passes $74/74$ at L2, and filters $6/12$ oscillating stress rules on $A{\to}B{\to}A$ ping-pong at L3 ($1.80\,\mathrm{s}$ median on $6$ L3 rejections, $1.76\,\mathrm{s}$ on $68$ L1--L3 survivors not run in L4, leaving L3 false-rejection rates open beyond $17/17$ L3-passing study patches).

\begin{table*}[!t]
\centering
\caption{Complete 15-row per-proposal Level-4 verification ledger on obstacle-perturbed $\mathcal{U}_{\mathrm{sel}}$ (12 scenarios: R4 51--52, R6 61--65, R7 76--80; full 12-hex rule SHA-256 vectors in Table~S1) distinguishing \texttt{Plan 12} summaries from \texttt{Pair k} common-valid intersections (\textbf{Rep.} sums repairs over valid runs of that rollout; $0$ invalid-pose executions/ticks across all 15 rows; contact sensors unavailable).}
\label{tab:app-rsi-ledger}
\footnotesize
\setlength{\tabcolsep}{3.1pt}
\begin{tabular}{@{}llcccccccccl@{}}
\toprule
\textbf{Arm / Proposal} & \textbf{Rule ID} & \textbf{Valid (Crash)} & \textbf{Subset} & \textbf{Inc.Rt} & \textbf{Solved} & \textbf{Trial} & \textbf{Route} & \textbf{NE $\downarrow$} & \textbf{$\mathrm{SPL}$ $\uparrow$} & \textbf{Rep.} & \textbf{Level-4 Gate Verdict} \\
\midrule
Rand Seed $r_0$ (All-12) & v901 (\texttt{0c5800}) & 10/12 (76,77) & Plan 12 & n/a & 2/12 & 16.7 & 23.3 & 19.23 & 0.152 & 6 & Rand Gen-1 base ($2/10$ val) \\
Rand Gen-1 ($j{=}1$ vs.\ $r_0$) & cand (\texttt{83c2bc}) & 11/12 (79) & Pair 9 & 23.3 & 1/9 & 11.1 & 16.7 & 17.89 & 0.111 & 7 & Rej.\ L4 (crash 79 \& SR) \\
Rand Gen-1 ($j{=}2$, Paired) & v902r (\texttt{3c615b}) & 12/12 (none) & Pair 10 & 23.3 & 3/10 & 30.0 & 40.0 & 10.39 & 0.287 & 6 & Prom.\ (2/2 act., +16.7 pp) \\
Rand Gen-1 ($j{=}2$, All-12) & v902r (\texttt{3c615b}) & 12/12 (none) & Plan 12 & n/a & 3/12 & 25.0 & 40.0 & 12.02 & 0.239 & 6 & 65-run Rand endpoint \\
Rand Gen-1 ($j{=}3$ vs.\ $j{=}2$) & cand (\texttt{12b69d}) & 11/12 (61) & Pair 11 & 41.7 & 5/11 & 45.5 & 43.3 & 13.15 & 0.175 & 12 & Rej.\ L4 (crash guard 61) \\
\midrule
LLM Seed $r_0$ (All-12) & v901 (\texttt{0c5800}) & 9/12 (76--78) & Plan 12 & n/a & 2/12 & 16.7 & 23.3 & 14.81 & 0.120 & 5 & Seed $r_0$ all-12 baseline \\
LLM Seed $r_0$ (Paired 9) & v901 (\texttt{0c5800}) & 9/12 (76--78) & Pair 9 & n/a & 2/9 & 22.2 & 33.3 & 14.81 & 0.160 & 5 & LLM Gen-1 paired base \\
LLM Gen-1 ($j{=}1$, Paired) & v902 (\texttt{a329c0}) & 12/12 (none) & Pair 9 & 33.3 & 5/9 & 55.6 & 63.3 & 8.67 & 0.393 & 26 & Prom.\ $r_1$ (2/2 act., +30.0) \\
\textbf{LLM Gen-1 ($j{=}1$, All-12)} & \textbf{v902 (\texttt{a329c0})} & \textbf{12/12 (none)} & \textbf{Plan 12} & \textbf{n/a} & \textbf{6/12} & \textbf{50.0} & \textbf{60.0} & \textbf{11.43} & \textbf{0.357} & \textbf{26} & \textbf{65-run LLM (+20.0 pp)} \\
LLM Gen-1 ($j{=}2$ vs.\ $r_1$) & cand (\texttt{eb978d}) & 12/12 (none) & Pair 12 & 60.0 & 7/12 & 58.3 & 56.7 & 10.58 & 0.445 & 18 & Rej.\ L4 ($60.0{\to}56.7$) \\
LLM Gen-1 ($j{=}3$ vs.\ $r_1$) & cand (\texttt{d14275}) & 11/12 (76) & Pair 11 & 63.3 & 3/11 & 27.3 & 40.0 & 14.47 & 0.254 & 26 & Rej.\ L4 (crash 76 \& SR) \\
\midrule
Gen-2 Rerun Base ($r_1$) & v902 (\texttt{a329c0}) & 12/12 (none) & Plan 12 & n/a & 6/12 & 50.0 & 60.0 & 12.84 & 0.334 & 24 & Fresh Gen-2 incumbent \\
\textbf{LLM Gen-2 ($j{=}1$ vs.\ $r_1$)} & \textbf{v903 (\texttt{f7405a})} & \textbf{12/12 (none)} & \textbf{Pair 12} & \textbf{60.0} & \textbf{9/12} & \textbf{75.0} & \textbf{80.0} & \textbf{6.75} & \textbf{0.452} & \textbf{18} & \textbf{Arch.\ $r_2$ (1/2 act., 2/3 all)} \\
LLM Gen-2 ($j{=}2$ vs.\ $r_2$) & cand (\texttt{6dc542}) & 11/12 (76) & Pair 11 & 76.7 & 2/11 & 18.2 & 15.0 & 17.15 & 0.123 & 25 & Rej.\ L4 (crash 76 \& SR) \\
LLM Gen-2 ($j{=}3$ vs.\ $r_2$) & cand (\texttt{26333d}) & 10/12 (76,80) & Pair 10 & 71.1 & 4/10 & 40.0 & 35.6 & 13.26 & 0.260 & 20 & Rej.\ L4 (crash 76,80 \& SR) \\
\bottomrule
\end{tabular}
\end{table*}

\begin{table*}[!t]
\centering
\caption{Validation freeze records (\texttt{wrap:} 8-hex wrapper digests vs.\ \texttt{rule:} 8-hex rule digests; planned-17 Trial/Route SR \& $\mathrm{SPL}_{\mathrm{Euclid}}$, valid NE, \textbf{Ctrl} = valid runs with $>0$ \texttt{pmg\_override\_ticks}, and solved tuples across (r04, r09, r13, r17)) and post-hoc paired held-out test stratification across the 36 jointly valid scenarios (38 valid total = $19$ override [$11/19 = 57.9\%$] + $19$ zero-override [$16/19 = 84.2\%$]).}
\label{tab:app-heldout-telemetry}
\footnotesize
\setlength{\tabcolsep}{1.50pt}
\begin{tabular}{@{}llcccccccl@{}}
\toprule
\textbf{Stage / Paired Subset} & \textbf{Digest Type \& ID} & \textbf{Valid} & \textbf{Solved} & \textbf{Trial} & \textbf{Route} & \textbf{NE (m)} & \textbf{$\mathrm{SPL}_{\mathrm{Euc.}}$} & \textbf{Ctrl} & \textbf{(r04, r09, r13, r17) / Paired Note} \\
\midrule
Val: Frozen TIC-VLA & \texttt{vla\_only} & 15/17 & 9/17 & 52.9 & 45.0 & 9.11 & 0.323 & 0/15 & (5/5, 1/5, 0/2[1v], 3/5[4v]) \\
Val: Base PMG + $r_2$ & \texttt{rule:f7405a82} & 17/17 & 1/17 & 5.9 & 5.0 & 24.18 & 0.020 & 14/17 & (0/5, 1/5, 0/2, 0/5) no gates, 14:57Z \\
Val: Spatial (no Turn) & \texttt{wrap:2d95e049} & 14/17 & 1/17 & 5.9 & 5.0 & 19.19 & 0.021 & 13/14 & (0/5[4v], 0/5, 0/2, 1/5[3v]) $r_{\mathrm{cal}}$ \\
Val: Turn Base (no rec.) & \texttt{wrap:351b4cb4} & 15/17 & 6/17 & 35.3 & 30.0 & 12.57 & 0.280 & 13/15 & (5/5, 0/5, 0/2, 1/5[3v]) \texttt{pmg\_base} \\
Val: EvoPMG-Nav ($r_2$) & \texttt{wrap:24164b9d} & 17/17 & 6/17 & 35.3 & 30.0 & 22.81 & 0.280 & 11/17 & (5/5, 0/5, 0/2, 1/5) \texttt{rule:f7405a82} \\
\midrule
Test: All-36 Paired & 36 common valid & 36/39 & 19$\to$26 & 52.8$\to$72.2 & 43.3$\to$67.8 & 15.15$\to$14.12 & 0.492$\to$0.689 & 18/36 & +19.4 Trial, +24.4 Route pp ($8\mathrm{W}/1\mathrm{L}$) \\
Test: Active-PMG (18) & $>0$ override ticks & 18/36 & 9$\to$11 & 50.0$\to$61.1 & n/a & 18.68$\to$18.64 & 0.462$\to$0.597 & 18/18 & +11.1 pp ($3\mathrm{W}$: 06,08,10; $1\mathrm{L}$: 81) \\
\textbf{Test: Repair-Active (15)} & \textbf{$\geq 1$ $r_2$ repair} & \textbf{15/36} & \textbf{7$\to$10} & \textbf{46.7$\to$66.7} & \textbf{n/a} & \textbf{20.73$\to$19.04} & \textbf{0.467$\to$0.666} & \textbf{15/15} & \textbf{+20.0 pp ($3\mathrm{W}$ r02 / $0\mathrm{L}$, 30R+30S)} \\
Test: Zero-Override (18) & $0$ override ticks & 18/36 & 10$\to$15 & 55.6$\to$83.3 & n/a & 11.63$\to$9.60 & 0.521$\to$0.782 & 0/18 & +27.8 pp ($5\mathrm{W}/0\mathrm{L}$: 21,23,59,74,83) \\
\bottomrule
\end{tabular}
\end{table*}

\subsection{Generalization protocol telemetry}
Table~\ref{tab:app-heldout-telemetry} separates \texttt{wrap:} and \texttt{rule:} digests; validation chose highest-completion \texttt{wrap:24164b9d} ($17/17$ valid, 19:01Z) over \texttt{wrap:351b4cb4} ($15/17$ valid, Scens.~69--70 crashes) and ungated runs ($1/17$). Per-run anchor-error diagnosis explains the validation gap against TIC-VLA ($9/17, 15\mathrm{v}, 9.11\,\mathrm{m}$ NE): on turned r04 (16--20), turn gating grounds $5/5$ anchors within $1.32\text{--}1.38\,\mathrm{m}$ ($\leq 2.5\,\mathrm{m}$) and solves $5/5$ ($0$ repairs); across r09 (41--45), r13 (55--56), and r17 (66--70), \emph{$0/12$ runs ground an anchor within $2.5\,\mathrm{m}$} ($8.38\text{--}9.12\,\mathrm{m}$ duplicate-door aliasing on r09 [$8$ repairs orbiting the wrong door], $22.36\text{--}22.52\,\mathrm{m}$ plaza anchors on r13 outside the $11.0\,\mathrm{m}$ hysteresis disc [$h_{\mathrm{term}}{=}0$, logging $0$ \texttt{pmg\_override\_ticks} and $0$ repairs on Scens.~55--56 so $152.57, 105.75\,\mathrm{m}$ NE reflects unguided outdoor VLA drift, whereas route-guided \texttt{wrap:351b4cb4} overrode $137$ and $1{,}592$ ticks to halt at $44.21, 48.39\,\mathrm{m}$; excluding zero-override r13, \texttt{wrap:24164b9d} averages $7.02$ vs.\ $7.38\,\mathrm{m}$ NE across the other $13$ joint runs], and $14.25\text{--}22.13\,\mathrm{m}$ aisle aliasing on r17 [$4$ repairs on Scen.~66]), separating r09/r17 wrong-landmark pursuit from r13 VLA drift.

On test ($38\mathrm{v}$, $148{,}361$ frames, locked 19:02Z), PMG resolves $21/38$ anchors ($0/21 \leq 2.5\,\mathrm{m}$: $3.78\text{--}5.38\,\mathrm{m}$ r20 [$5$], $7.38\text{--}8.36\,\mathrm{m}$ r03 [$5/5$ solved via fallback], $28.26\text{--}28.32\,\mathrm{m}$ r02 pre-turn latches [$5/5$ solved via fallback vs.\ $2/5$ VLA], $27.93\,\mathrm{m}$ $0$-override r15 Scen.~59, $35.05\text{--}37.95\,\mathrm{m}$ r10/r14 false locks [$0/5$]) and overrides $19/38$ runs ($3{,}710$ queries; $3{,}586$ over $18/36$ paired Active-PMG runs, $71$ stalls, $60$ repairs [$30\RP, 30\SW$]), decomposing the $+24.44$ pp jointly valid macro gain into $+3.89$ pp \texttt{Active-PMG} ($15.9\%$, exploratory route 95\% $[-8.3,+20.0]$: r02 $+3/5$, r20 $-1/4$) plus $+20.56$ pp \texttt{Zero-Override} ($84.1\%$, $[+4.4,+43.3]$: r05 $+2/5$, r15 $+1/1$ [1-trial Scen.~59 = $+11.11$ pp, $45.5\%$ of macro delta], r18 $+1/5$, r20 $+1/4$; in Table~5, $\sigma_{\mathrm{corr}}{=}1$ logs $3{,}132$ R3 override ticks vs.\ $0$ on R7). Unlike R6's $3.4\,\mathrm{m}$ cone offset, $28\text{--}38\,\mathrm{m}$ r02/r10/r14 offsets are false locks: across $36$ joint runs (All-39 95\% $[+4.4,+48.9]$), $15$ cap-$4$ runs ($2\RP{+}2\SW{=}60$, $7.38\text{--}37.95\,\mathrm{m}$) see $11/15$ hit a 5th stall entering fallback ($f_{\mathrm{fb}}{=}1$; $4/15$ timeout, $0/4$ solved), with $10/11$ fallback runs ($10/15$, $3/3$ r02 wins Scens.~06,08,10; $1$ zero-repair loss Scen.~81) arriving post-fallback ($+20.0$ pp observational; Table~4A isolates recovery). Under paired $4\,\mathrm{Hz}$ shadow DINO+PMG ($372.8$ vs.\ $387.1\,\mathrm{ms}$ \texttt{observe\_mean\_ms}), the $+27.8$ pp zero-override delta ($10/18{\to}15/18$) is consistent with single-pass VLA/RTX variance.

For Main Fig.~4 ($10\,\mathrm{Hz}$ at $f{=}7{+}6t$; $358, 324$ contiguous steps on arriving runs, $606$-frame archive-sync gaps $(733,1339),(2473,3079)$ on \texttt{vla\_dev\_r2} and $(1483,2089)$ on \texttt{lateral\_v910\_r2}, dotted), Scen.~31 (Fig.~4a, $F_{\max}{=}3900$, start $(-8.20, 52.20)$, goal $(-3.00, 10.87)\,\mathrm{m}$) logs $390$ samples to $f{=}3541$ ($26.26\,\mathrm{m}$ timeout NE at $f{=}3900$; pass-1 arrived at $f{=}3168$), $649$ PCA samples ($13.03\,\mathrm{m}$ NE), and $358$ $\sigma_{\mathrm{corr}}{=}1$ samples entering at $f{=}2151$ ($35.85\,\mathrm{s}, 1.50\,\mathrm{m}$ NE, $0.932$ SPL). On Scen.~04 (Fig.~4b, $r_{\mathrm{cal}}, W{=}2.0\,\mathrm{s}$, start $(-3.00, -1.20)\,\mathrm{m}$, goal $(9.52, 2.33)\,\mathrm{m}$, anchor $(10.54, 2.32)\,\mathrm{m}$ at $6.75\,\mathrm{s}$ [$f{=}405$]), \texttt{p\_exp3\_ob\_v904\_r1} executes $324$ $10\,\mathrm{Hz}$ queries ($f{=}7,13,\dots,1945$): $79$ pre-latch VLA queries ($f{=}7\text{--}475$, \texttt{no\_pmg\_payload}), latch onto $c_1 = (9.54, 2.32)\,\mathrm{m}$ ($b{=}1, j{=}6, 180^\circ$) at $8.00\,\mathrm{s}$ ($f{=}480$), and $245$ uninterrupted PMG override queries ($f{=}481\text{--}1945$: $242\CT{+}2\RP{+}1\SW$, $0$ post-latch VLA passthroughs); the $0.94{\times}0.40{\times}1.00\,\mathrm{m}$ box at $(8.24, 1.59)\,\mathrm{m}$ ($8.02\,\mathrm{s}, f{=}481$, fused at $4\,\mathrm{Hz}$ $f{=}525$, logged on trace $f{=}526$; JSON stores moving $10\,\mathrm{Hz}$ samples plus no-recovery outcomes) blocks physical progress along the 1-waypoint \texttt{direct\_visible} segment without invading $c_1$'s $0.45\,\mathrm{m}$-inflated pose clearance (keeping \texttt{reachable}$=1$ and $\mathrm{rv}{=}1$, as R1 has no \texttt{non\_blocking} clause), firing $\RP$ at $11.32\,\mathrm{s}$ ($f{=}679$), $4.10\,\mathrm{s}$-spaced $\SW$ ($15.42\,\mathrm{s}$) to $c_2 = (9.68, 1.82)\,\mathrm{m}$ ($j{=}7, 210^\circ$), and $\RP$ ($19.52\,\mathrm{s}$), logging final $10\,\mathrm{Hz}$ sample $(9.0813, 0.8877)\,\mathrm{m}$ at $f{=}1945$ ($1.5075\,\mathrm{m}$ from goal) before crossing $<1.50\,\mathrm{m}$ at $f{=}1946$ ($32.43\,\mathrm{s}$, $1.4998\,\mathrm{m}$ NE, $0.879$ SPL; no-recovery \texttt{p\_exp3\_ob\_norepair\_r1} halts at $(7.78, 1.54)\,\mathrm{m}$ plus creep to $f{=}4200$ [$1.8504\,\mathrm{m}$ NE]; pass-2 $r_{\mathrm{lat}}$ \texttt{p\_exp3\_ob\_v910\_r2} ends at $(-3.813, 0.093)\,\mathrm{m}$ [$13.52\,\mathrm{m}$ NE], whereas pass-1 \texttt{p\_exp3\_ob\_v910\_r1} arrived at $f{=}1482, 1.50\,\mathrm{m}$).

\begin{table}[!t]
\centering
\caption{Grounding accuracy and mean resolution time $t_{\mathrm{anc}}$ (s) over $2.5\,\mathrm{m}$-accurate runs (count in parentheses; Persistent vs.\ Single-Frame on all-$48$ common-resolved: $11.53\,\mathrm{s}$ vs.\ $11.85\,\mathrm{s}$; on $13$-run jointly accurate intersection: $5.87\,\mathrm{s}$ vs.\ $5.56\,\mathrm{s}$).}
\label{tab:app-grounding-detail}
\footnotesize
\setlength{\tabcolsep}{2.1pt}
\begin{tabular}{@{}lcccc@{}}
\toprule
\textbf{Variant} & \textbf{Subset} & \textbf{Solved} & \textbf{$2.5\,\mathrm{m}$ Acc.} & \textbf{Mean $t_{\mathrm{anc}}$} \\
\midrule
Frame-Pruned (\texttt{recent}) & N=58 & 40/58 & 27.6\% (16/58) & 5.78\,s (n=16) \\
\textbf{Persistent PMG} & \textbf{N=58} & \textbf{45/58} & \textbf{34.5\% (20/58)} & \textbf{4.80\,s (n=20)} \\
\midrule
w/o Door Geometry Filter & n=24 tgt & 15/24 & 0.0\% (0/24) & n/a (n=0) \\
w/o Sequential Pass-By Gate & n=24 tgt & 20/24 & 41.7\% (10/24) & 2.88\,s (n=10) \\
w/o Plural Clustering & n=24 tgt & 20/24 & 45.8\% (11/24) & 3.07\,s (n=11) \\
w/o Synonym Expansion & n=24 tgt & 21/24 & 29.2\% (7/24) & 5.39\,s (n=7) \\
\textbf{Full Grounding} & \textbf{n=24 tgt} & \textbf{24/24} & 41.7\% (10/24) & \textbf{2.85\,s (n=10)} \\
\bottomrule
\end{tabular}
\end{table}

\begin{table}[!t]
\centering
\caption{Hardware-stratified latency ($2$ offline CPU harness rows + $4$ GPU rows reporting median and mean across the $57/58$ valid primary L40S runs).}
\label{tab:app-latency}
\footnotesize
\setlength{\tabcolsep}{1.20pt}
\begin{tabular}{@{}llcccc@{}}
\toprule
\textbf{Stage} & \textbf{Host (N)} & \textbf{Med.\ (ms)} & \textbf{Mean/p95} & \textbf{Sim Clock} & \textbf{Note} \\
\midrule
State Check & CPU ($125\mathrm{k}$) & $0.0022$ & $0.004$ (p95) & $4\,\mathrm{Hz}$ & Harness \\
Stall + A* & CPU ($902$) & $0.031$ & $0.074$ (p95) & Event & Max $0.71$ \\
PMG Call & L40S ($57$v) & $0.138$ & $0.145$ (mean) & $10\,\mathrm{Hz}$ & Run mean \\
TIC-VLA & L40S ($57$v) & $199.2$ & $211.0$ (mean) & Async & Run mean \\
DINO+RGBD & L40S ($57$v) & $326.0$ & $337.1$ (mean) & $4\,\mathrm{Hz}$ & Sync step \\
RTX Frame & L40S ($57$v) & $32.7$ & $34.9$ (mean) & $60\,\mathrm{Hz}$ & p50; $8.7\times$ \\
\bottomrule
\end{tabular}
\end{table}

\subsection{Runtime latency breakdown}
In Table~\ref{tab:app-grounding-detail}, $t_{\mathrm{anc}}$ averages over $2.5\,\mathrm{m}$-accurate runs ($4.80$ vs.\ $5.78\,\mathrm{s}$; $11.53$ vs.\ $11.85\,\mathrm{s}$ on $48$ common-resolved runs; $5.87$ vs.\ $5.56\,\mathrm{s}$ on $13$ joint-accurate runs; $14$ \texttt{recent} runs evict out-of-view final anchors while retaining visible tracks with archived list-length IDs [fixed via \texttt{monotonic\_track\_ids}], and $57$ joint Table~4B runs split into $36$ both [$34/36$], $8$ \texttt{recent}-only [$0/8{\to}2/8$], $0$ persistent-only, and $13$ neither [$6/13{\to}9/13$]). On R6 (Table~4C), Aisle-05's goal lies $3.32\text{--}3.58\,\mathrm{m}$ past the cone centroid ($10/24{\leq}2.5\,\mathrm{m}$ Full Grounding = $10/10$ R2 at $2.85\,\mathrm{s}$; w/o clustering drops R6 to $6/10$). In Table~\ref{tab:app-latency}, two CPU harness rows ($125\mathrm{k}$ ticks, $902$ stalls) accompany four L40S rows across the $57/58$ valid primary runs ($11.4\text{--}12.0\,\mathrm{GB}$ VRAM, $4/10/60\,\mathrm{Hz}$ sim clock): frame-wall p50 has median $32.7\,\mathrm{ms}$ (mean $34.9\,\mathrm{ms}$, IQR $27.9\text{--}42.3\,\mathrm{ms}$ vs.\ $16.7\,\mathrm{ms}$ step) and wall-to-sim ratio $60\,\mathrm{wall\_s}/\mathrm{sim\_frames}$ has median $8.7\times$ (IQR $7.7\text{--}9.5\times$, agg.\ $7.8\times$, range $5.7\text{--}17.8\times$) due to sync RTX and $4\,\mathrm{Hz}$ DINO ($326.0\,\mathrm{ms}$), while PMG adds $0.031\,\mathrm{ms}$ CPU and $0.138\,\mathrm{ms}$ wrapper cost. Diagnostics confirm $20\,\mathrm{m}$ R2 denesting ($4.56{\to}1.49\,\mathrm{m}$ NE, $10/10$); crash imputation shifts w/o-plural NE $3.27{\to}3.82\,\mathrm{m}$ and $\sigma_{\mathrm{corr}}{=}1$ NE $8.67{\to}9.95\,\mathrm{m}$.

\end{document}